\RequirePackage{fix-cm}
\documentclass[11pt,letterpaper]{article}

\usepackage[margin=1in]{geometry}
\usepackage[T1]{fontenc}
\usepackage[utf8]{inputenc}
\usepackage{newtxtext}            
\usepackage[scaled=0.92]{helvet}  
\usepackage{microtype}
\usepackage{setspace}

\usepackage{amsmath}
\usepackage{newtxmath}  

\usepackage{multirow}
\usepackage{booktabs}
\usepackage{array}
\usepackage{adjustbox}

\usepackage{graphicx}
\usepackage{float}
\usepackage{placeins}  
\usepackage[font=small,labelfont=bf,textfont=it]{caption}  

\usepackage{xcolor}
\usepackage{textcomp}

\usepackage{authblk}
\usepackage{titlesec}

\usepackage[authoryear,round]{natbib}

\usepackage{url}
\usepackage[hyperfootnotes=false]{hyperref}

\titlespacing\section{0pt}{6pt plus 1pt minus 1pt}{3pt plus 1pt minus 1pt}
\titlespacing\subsection{0pt}{4pt plus 1pt minus 1pt}{4pt plus 1pt minus 1pt}
\titlespacing\subsubsection{0pt}{3pt plus 1pt minus 1pt}{3pt plus 1pt minus 1pt}
\titleformat{\section}{\large\bfseries\sffamily}{\thesection}{1em}{}
\titleformat{\subsection}{\normalsize\bfseries\sffamily}{\thesubsection}{1em}{}
\titleformat{\subsubsection}{\small\sffamily\bfseries}{\thesubsubsection}{1em}{}

\newcommand{\panellabel}[2]{%
    \makebox[#1][l]{\textbf{#2}}\par\nobreak\vspace{1pt}%
}

\definecolor{darkblue}{rgb}{0,0,0.55}

\hypersetup{
    colorlinks=true,
    linkcolor=darkblue,
    citecolor=darkblue,
    urlcolor=darkblue,
    breaklinks=true,
    plainpages=true
}

\newcommand{\cref}[3]{\hyperref[#2]{#1~\ref*{#2}{#3}}}
\newcommand{\crefs}[3]{\hyperref[#2]{#1~\ref*{#2}-\ref*{#3}}}
\newcommand{\colref}[2]{\hyperref[#2]{#1~\ref*{#2}}}
\newcommand{\eqnref}[1]{\hyperref[#1]{Equation~(\ref*{#1})}}
\newcommand{\figref}[1]{\colref{Figure}{#1}}
\newcommand{\subfigref}[2]{\cref{Figure}{#1}{#2}}
\newcommand{\subfigsref}[3]{\hyperref[#1]{Figures~\ref*{#1}#2} and \hyperref[#1]{\ref*{#1}#3}}

\newcommand{\secref}[1]{\colref{Section}{#1}}
\newcommand{\tabref}[1]{\colref{Table}{#1}}

\title{\sffamily\bfseries 3D reconstruction and phenotyping of plants in field
conditions using drone-based and 360-degree panoramic imaging}

\author[1]{Shambhavi Joshi}
\author[2]{Ashlyn Rairdin}
\author[2]{Elizabeth Tranel}
\author[1]{Talukder Jubery}
\author[1]{Soumik Sarkar}
\author[2]{Asheesh K. Singh}
\author[2]{Arti Singh}
\author[1]{Baskar Ganapathysubramanian}
\author[1]{Adarsh Krishnamurthy\thanks{Corresponding author:
\href{mailto:adarsh@iastate.edu}{adarsh@iastate.edu}}}

\affil[1]{Department of Mechanical Engineering, Iowa State University,
Ames, IA, United States}

\affil[2]{Department of Agronomy, Iowa State University,
Ames, IA, United States}

\date{}

\begin{document}

\maketitle

\begin{abstract}

\noindent Neural 3D reconstruction methods are usually compared by the quality of their rendered images rather than by the quality of the reconstructed geometry, from which plant traits are measured. Plant studies of neural reconstruction have also mostly been conducted indoors. We therefore compared the reconstructed geometry and canopy traits of field-grown soybean and mungbean plants across three imaging platforms and four neural reconstruction methods. The plants were imaged at three different time-points using a handheld smartphone, a drone, and a 360\textdegree{} camera on a ground robot, and were reconstructed using Nerfacto, Instant-NGP, 3D Gaussian Splatting (3DGS), and 2D Gaussian Splatting (2DGS). We used the close-range handheld reconstructions as a reference for the geometry of the drone and 360\textdegree{} reconstructions. We also measured the canopy height and projected canopy area of individual plants from the reconstructions. Rendered image quality was a poor indicator of geometric agreement and trait stability. The drone 3DGS reconstructions had high image quality but contained floating geometry above the canopy which affected trait measurements, whereas the Nerfacto reconstructions agreed best with the handheld reference despite their low image quality. The 360\textdegree{} robot gave canopy areas close to those from the drone, but not reliable heights. This study shows that neural reconstruction methods for plant phenotyping should therefore be compared by geometric agreement and trait reliability along with rendered image quality. Overall, we found that 2DGS combined high image quality with stable trait measurements, and that drone imaging with 2DGS or Nerfacto is a practical platform for measuring plant traits in the field.

\end{abstract}

\noindent\textbf{Keywords:} Neural Radiance Fields, Gaussian Splatting,
Drone, 360\textdegree{} camera, Plant phenotyping

\section{Introduction}
\label{sec:intro}

\begin{figure}[t!]
    \centering
    \includegraphics[width=\textwidth,trim=0cm 8cm 0cm 8cm, clip,height=0.78\textheight,keepaspectratio]{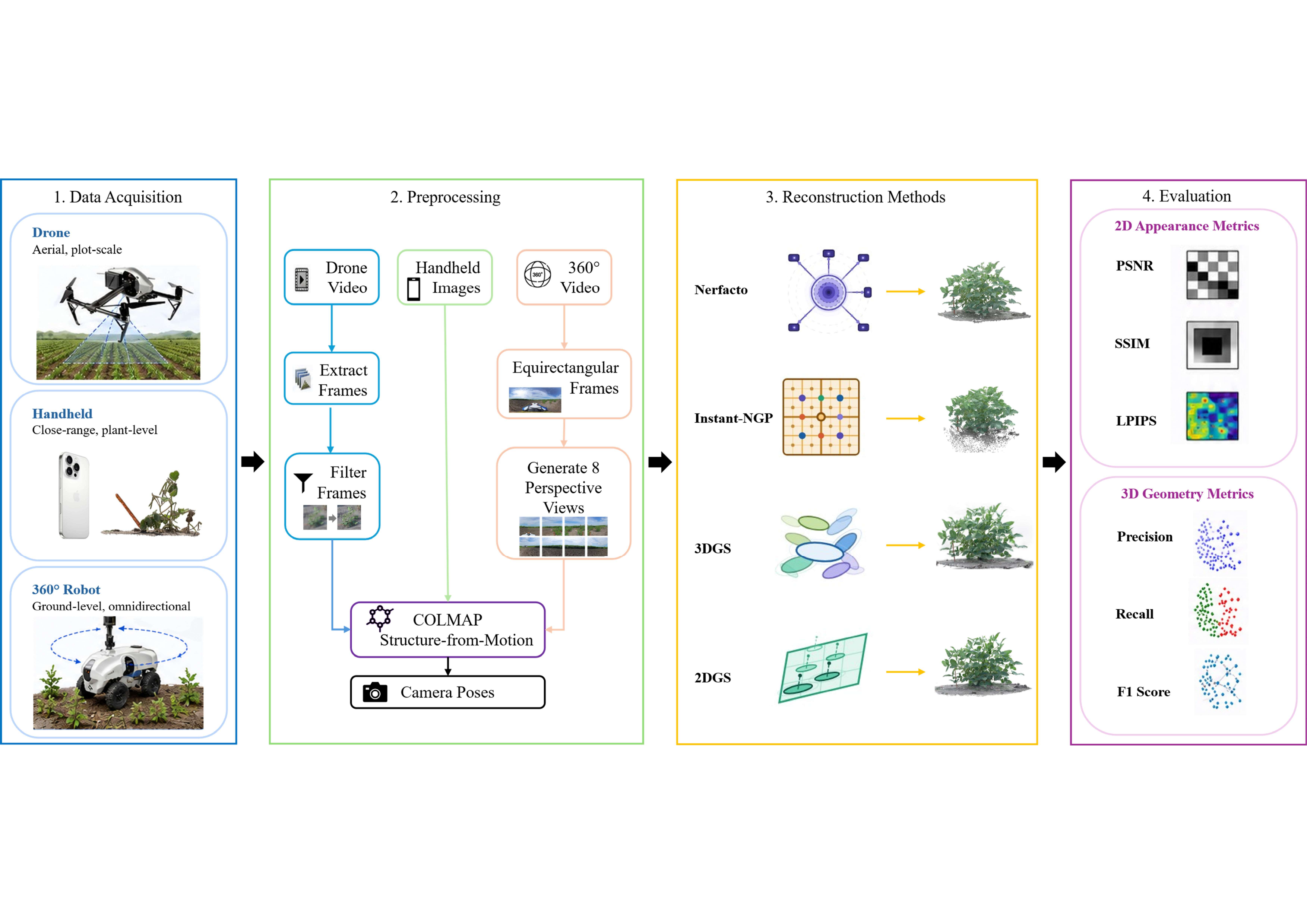}
    \caption{Overview of the study. Field-grown soybean and mungbean plants were imaged on three dates (DC1, DC2, DC3) with three platforms: an aerial drone, a handheld smartphone, and a 360\textdegree{} camera on a ground robot. Camera poses were estimated with COLMAP, and the datasets were reconstructed with four neural methods (Nerfacto, Instant-NGP, 3DGS, and 2DGS). Reconstructions were evaluated with 2D photometric metrics (PSNR, SSIM, LPIPS) on held-out views and with geometric agreement metrics (Precision, Recall, F1) against handheld reference reconstructions.}
    \label{fig:Overview}
\end{figure}

Plant height and canopy size are among the traits most often recorded in breeding and crop physiology, because they are related to light interception, biomass, and yield~\citep{fiorani_future_2013, ninomiya_high-throughput_2022}. Phenotyping has not kept pace with genotyping, and manual measurement of these traits remains slow, labor-intensive, and costly~\citep{ninomiya_high-throughput_2022, li_survey_2025}. Traits such as height and canopy size describe the three-dimensional (3D) arrangement of a plant, but a two-dimensional image records only a flat projection of that arrangement, and this projection limits the accuracy with which these traits can be measured from images~\citep{li_survey_2025}. 3D sensing avoids this limitation, but current tools have practical drawbacks. LiDAR, for example, measures geometry directly but is expensive and does not penetrate dense canopies well~\citep{paulus_measuring_2019, li_survey_2025}. Image-based methods such as structure-from-motion (SfM) with multi-view stereo require only an RGB camera, but they rely on matching the same features across images. Feature matching is challenging in foliage, where leaves look alike and occlude one another, and reconstructions of complex field canopies have been reported to fail~\citep{okura_3d_2022, stuart_highfidelity_2025, ninomiya_high-throughput_2022}.

These limitations have motivated the exploration of learning-based approaches to 3D reconstruction. Neural scene representations offer an alternative, because scene appearance and geometry are learned from posed RGB images without explicit feature correspondences during scene reconstruction. However, camera poses are often estimated using SfM, which still relies on feature matching. Neural Radiance Fields (NeRF) represent the scene as a continuous field of color and volume density, learned by differentiable volume rendering~\citep{mildenhall_nerf_2021}. Instant-NGP and Nerfacto are NeRF variants: Instant-NGP shortens training duration with a multiresolution hash encoding~\citep{muller_instant_2022}, and Nerfacto combines several such improvements to make training more stable on outdoor scenes~\citep{tancik_nerfstudio_2023}. 3D Gaussian Splatting (3DGS) instead represents the scene with explicit anisotropic Gaussians that are rendered by rasterization~\citep{kerbl_3d_2023}, and 2D Gaussian Splatting (2DGS) uses flat, oriented discs, which are aligned with surfaces by regularization losses~\citep{Huang2DGS2024}. Both families are trained to reproduce the input images and are usually compared by their rendering quality on held-out views~\citep{mildenhall_nerf_2021, kerbl_3d_2023}. However, a model can render a realistic image and still place material away from the true surface. Radiance fields can lower their rendering error by spreading density through empty space~\citep{Barron_2022_CVPR, barron_zip-nerf_2023}, and 3D Gaussians do not have a surface orientation, so the depth they imply is not consistent between views~\citep{guedon_sugar_2024, Huang2DGS2024}. For wheat, \citet{stuart_highfidelity_2025} needed a purpose-built conversion to compare Gaussian models with reference scans and noted that the choice of conversion itself affected the results. Comparing the geometry of the two families therefore requires a common extraction procedure.

In plant phenotyping, neural reconstruction has been applied to greenhouse plants~\citep{hu_high-fidelity_2024}, to tomato crop morphology~\citep{choi_nerf-based_2024}, and, in our own greenhouse work, to plants at several growth stages~\citep{joshi_neural_2026}. \citet{stuart_highfidelity_2025} compared Nerfacto and 3DGS on 20 wheat plants imaged six times on a robotic turntable (112 plant instances; eight captures were missing due to a technical issue) and validated both against handheld structured-light scans in a metric frame, finding that 3DGS rendered better and covered the scans more completely; these studies were carried out indoors. In the field, wind, changing illumination, and repetitive canopy texture make reconstruction harder~\citep{li_survey_2025, arshad_evaluating_2024}, and \citet{arshad_evaluating_2024} reported problems caused by unstable camera orbits, exposure changes, and plant motion.

Beyond the environment, the imaging platform also matters, because it determines the available views of a plant. Drones cover whole plots along repeatable paths but view the canopy from above~\citep{zhang_application_2012, maes_perspectives_2019}. Ground robots with omnidirectional cameras view stems and lower leaves close to the soil~\citep{mcguire_high_2021}, but spherical projection distributes image resolution unevenly and complicates feature matching~\citep{song_robust_2018, da_Silveira_2022}. Handheld capture gives close, high-overlap images of single plants but does not scale to field plots. Calibration and trajectory stability strongly affect NeRF convergence~\citep{remondino_critical_2023}, yet most agricultural studies use a single crop and a single imaging setup~\citep{tsouros_review_2019}, and evaluations spanning crops and imaging modalities have been called for~\citep{li_survey_2025}. In our preliminary conference work, we compared the three platforms using a single method, Nerfacto, without temporal variation~\citep{joshi_drone-based_2026}.

It therefore remains unclear how the imaging platform and the reconstruction method affect measurements derived from the reconstructed geometry, and whether rendering quality is a useful guide to these measurements. We address these questions with field-grown soybean and mungbean imaged on three dates by a drone, a handheld smartphone, and a 360\textdegree{} camera on a ground robot, and reconstructed with Nerfacto, Instant-NGP, 3DGS, and 2DGS (\figref{fig:Overview}). Because we did not make manual or instrument measurements, we use the close-range handheld reconstructions as a reference and report agreement and reliability rather than accuracy. The contributions of this work are:

\begin{enumerate}
    \item A controlled comparison of three imaging platforms and four reconstruction methods, with geometry extracted from the models by a common depth-fusion procedure and scaled using fiducial boards of measured size.

    \item An assessment of geometric agreement with a close-range handheld reference and of trait reliability (coverage, stability under stricter fusion, and agreement between methods) for canopy height and projected canopy area, alongside rendered image quality.

    \item Practical guidance on choosing a platform and method for measuring plant traits from 3D reconstructions, including the strengths and limits of drone imaging with 2DGS or Nerfacto, close-range handheld imaging, and ground-level 360\textdegree{} capture.
\end{enumerate}

\section{Materials and Methods}
\label{sec:methods}

\subsection{Field Experiment}
\label{sec:field}

\begin{figure}[t!]
    \centering
    \includegraphics[width=\textwidth,height=0.78\textheight,keepaspectratio]{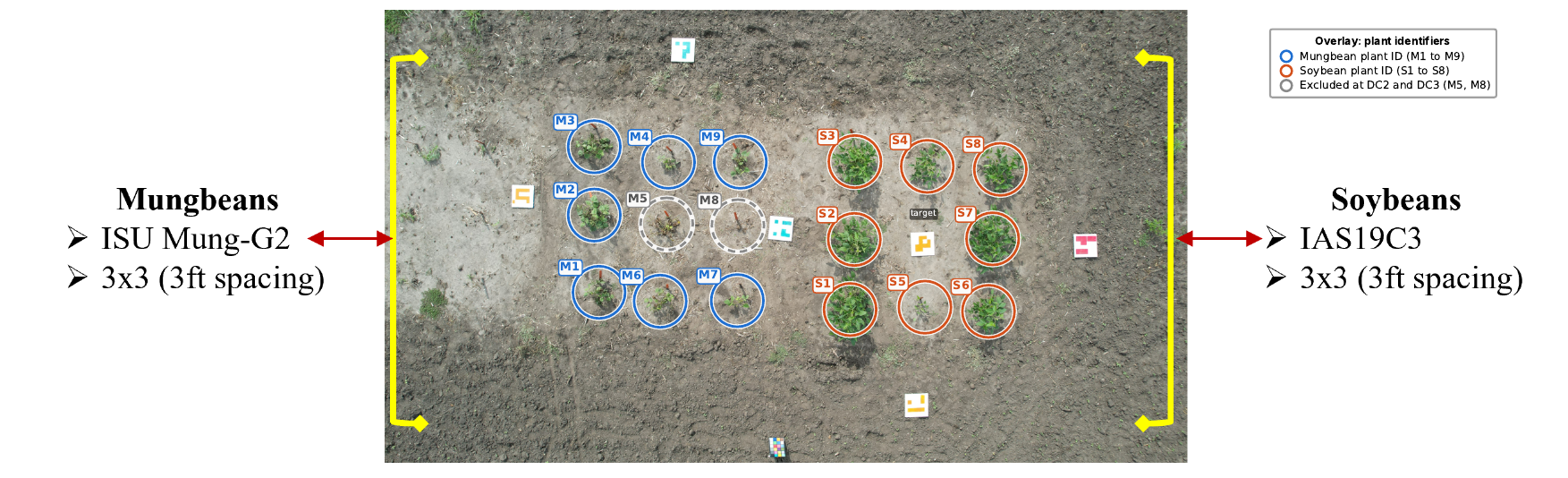}
    \caption{Aerial view of the field setup at Burkey Farm, Iowa State University. Mungbean (ISU Mung-G2, left) and soybean (IAS19C3, right) were each planted in a 3$\times$3 grid with 0.91~m (3~ft) spacing between plants. Fiducial boards placed on the soil were used as ground control targets.}
    \label{fig:field_setup}
\end{figure}

The study was carried out at the Burkey Farm research facility of Iowa State University (Ames, IA, USA). Two legume species were grown: soybean (\textit{Glycine max}, cultivar IAS19C3) and mungbean (\textit{Vigna radiata} (L.) Wilczek, cultivar ISU Mung-G2), both cultivars developed by breeding programs at Iowa State University. These species were chosen for their contrasting canopy architectures, with soybean developing dense, overlapping foliage and complex branching, and mungbean forming a more open canopy with clearer leaf separation, so that reconstruction fidelity could be evaluated over a range of structural complexity.

Each species was planted in a $3 \times 3$ grid, referred to below as a plot, with 0.91~m (3~ft) spacing between plants, and the two plots were 1.8~m (6~ft) apart (\figref{fig:field_setup}). Seeds were sown in late June 2025. Each hill was seeded with three to five seeds and later thinned to a single plant. A plant did not emerge at the center position of the soybean grid, so this position was used to hold a ground control target during the data collections. Thus, the soybean plot contained eight plants (S1 to S8). All nine mungbean plants (M1 to M9) were present at the first data collection. Plant M8 died before the second collection, and plant M5 had lost most of its leaves by then, so both were excluded from the trait analysis at the second and third collections. The analysis includes 47 plant-dates: eight soybean plants at each date, and nine, seven, and seven mungbean plants at the first, second, and third, respectively.

Ground control targets were placed on the soil around the plants at the data collections, at approximately the same positions each time. They consisted of square fiducial boards with ArUco-style coded cell patterns and two black-and-white checkerboards, and they were used to determine the metric scale, to locate the plants, and to check the reconstructed geometry.

Data were collected at approximately 39, 60, and 66 days after planting (DAP), referred to as DC1, DC2, and DC3. DC1 was planned for early vegetative growth, and DC2 and DC3 were scheduled close together around the expected transition to reproductive growth, when canopy structure changes quickly. We refer to DC1 to DC3 as collection dates rather than as validated growth stages. DC1 and DC3 were recorded around midday under clear skies, and DC2 was recorded in the early morning under similarly stable light. Wind was low during the three data collections.

The platforms used at these data collections differ in how much of the field a session covers. A drone or 360\textdegree{} robot session covers a whole species plot, so its reconstruction contains all plants of that species, the soil around them, and the nearby ground control targets. Handheld capture proceeds plant by plant, so each handheld reconstruction contains a single plant. To compare the platforms on the same basis, we used the individual plant as the unit of analysis. The drone and 360\textdegree{} reconstructions were divided into one region per plant, so that the comparisons were made between reconstructions of the same plant on the same date. Because the handheld images were taken close to the plants with high overlap, the handheld reconstructions were used as the plant-level reference for the geometric comparison. They are themselves neural reconstructions, not independent measurements, so we refer to them as the handheld reference rather than as ground truth, and we describe comparisons with them as agreement rather than accuracy. The drone and 360\textdegree{} reconstructions always contain several ground control targets, whereas a handheld reconstruction contains a target only when one lay close enough to the plant to appear in the images (\secref{sec:scaling}).

\subsection{Imaging Platforms}
\label{sec:platforms}

\begin{figure}[b!]
    \centering

    \panellabel{0.95\textwidth}{A}
    \includegraphics[
        width=0.95\textwidth,
        trim={0 0 2.5cm 0},
        clip,height=0.34\textheight,keepaspectratio]{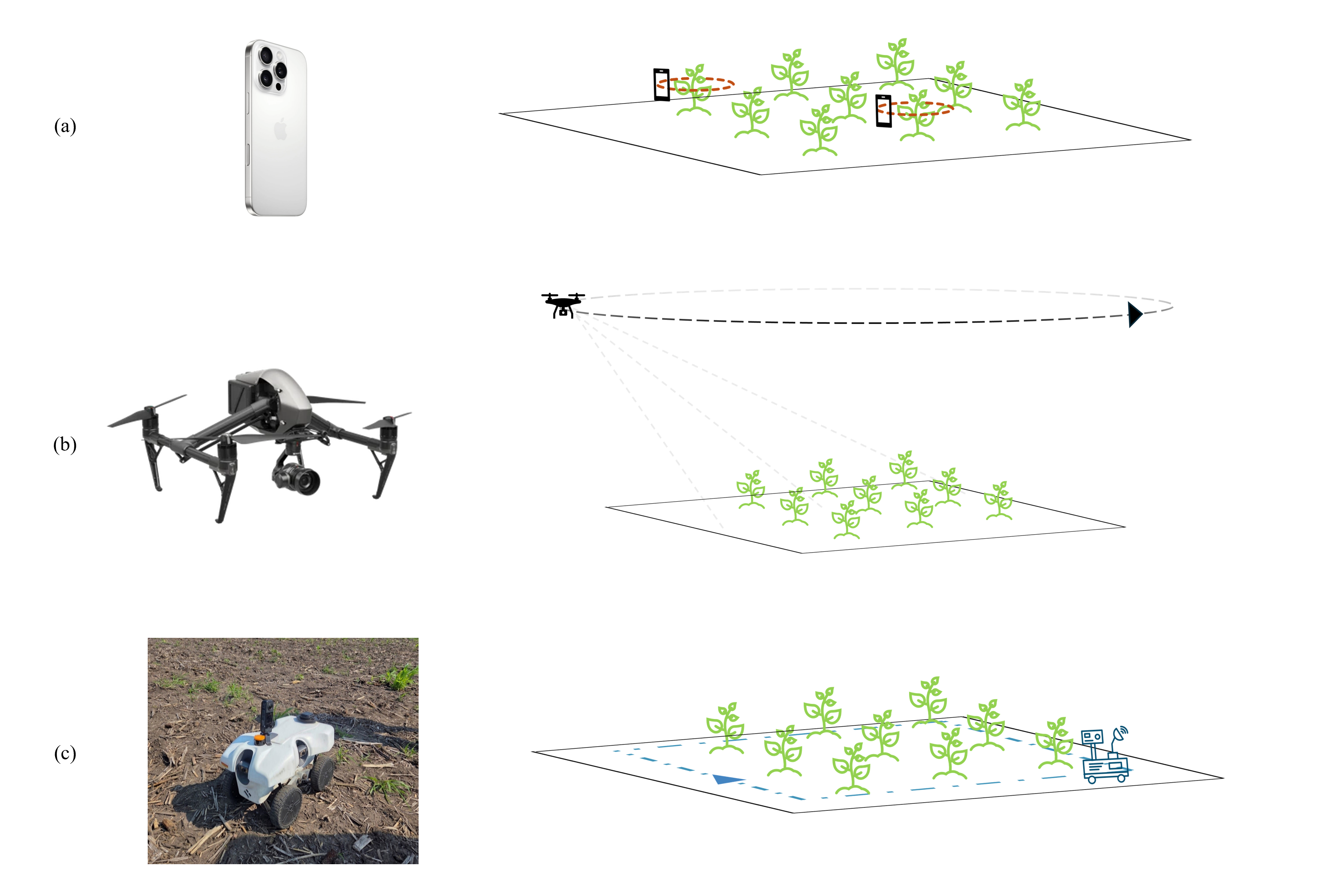}

    \par\vspace{0.8em}

    \panellabel{0.95\textwidth}{B}
    \includegraphics[width=0.95\textwidth,height=0.34\textheight,keepaspectratio]{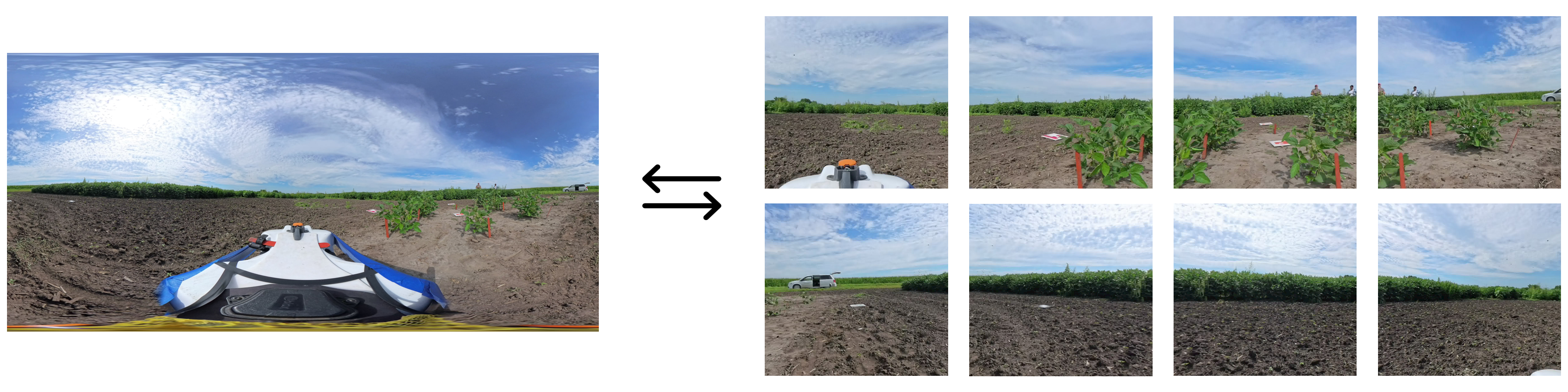}

    \caption{Imaging platforms, acquisition paths, and image preprocessing. \textbf{(A)} Imaging platforms (left column) and their corresponding acquisition paths (right column). The platforms cover distinct spatial scales and viewpoint geometries: plant-level close-range handheld capture, plot-level aerial drone coverage, and ground-level omnidirectional imaging with the 360\textdegree{} robot. \textbf{(B)} Conversion of a 360\textdegree{} equirectangular image into multiple perspective views for reconstruction and camera pose estimation.}

    \label{fig:PlatformPath}
\end{figure}

The three platforms were chosen to cover a range of viewing geometries, from an aerial view of both plots to close-range and ground-level views of the plants. All three were used at DC1, DC2, and DC3. Their main parameters are listed in \tabref{tab:data_acquisition}, and the platforms and their paths are shown in \subfigref{fig:PlatformPath}{A}.

\begin{table}[t!]
\centering
\caption{Data acquisition parameters of the three imaging platforms.}
\label{tab:data_acquisition}
\small
\setlength{\tabcolsep}{5pt}
\renewcommand{\arraystretch}{1.2}
\begin{adjustbox}{max width=\linewidth,max totalheight=0.85\textheight}
\begin{tabular}{>{\raggedright\arraybackslash}p{3.4cm}>{\raggedright\arraybackslash}p{3.9cm}>{\raggedright\arraybackslash}p{3.5cm}>{\raggedright\arraybackslash}p{3.9cm}}
\toprule
\textbf{Parameter} & \textbf{Drone} & \textbf{Handheld} & \textbf{360\textdegree{} robot} \\
\midrule
Device & DJI Inspire~2 with Zenmuse X5S (45~mm) & iPhone~16 Pro & Insta360~X4 on TerraSentia robot \\
Data format & Video frames & Video frames & Video frames \\
Frame resolution & $\sim$4K & $\sim$4K & 5.7K \\
Frames per session & $\sim$300 after filtering & $\sim$100 per plant & $\sim$300 frames $\times$ 8 views \\
Capture height or distance & $\sim$6~m & $\sim$0.5 to 1~m & $\sim$1 to 2~m \\
Path & Near-circular orbit & Circle around each plant & Square around each plot \\
Viewing geometry & Oblique, downward & Close range, all around & Spherical (equirectangular) \\
Coverage & Plot & Single plant & Plot \\
\bottomrule
\end{tabular}
\end{adjustbox}
\end{table}

\textbf{Handheld smartphone.} Close-range images were taken with an iPhone 16 Pro~\citep{apple_iphone16pro} by walking in a circular path around each plant at a distance of approximately 0.5 to 1~m. Videos were recorded along this path, and approximately 100 frames were extracted per plant per session, so that successive frames overlapped. Only the RGB camera was used, without the depth sensor, so that the handheld data remain comparable with the data from the other two platforms. Handheld capture, with the shortest distance and the highest overlap of the three platforms, gives the most complete view of a single plant, and close-range capture has been used for reliable neural reconstruction of single plants in both field~\citep{arshad_evaluating_2024} and greenhouse~\citep{joshi_neural_2026} settings. For this reason, the handheld reconstructions are used as the reference for the geometric comparison (\secref{sec:field}). Because the plants have to be photographed individually by hand, however, the handheld smartphone is not a practical field platform, and the drone and the 360\textdegree{} robot are the candidate platforms for field-scale phenotyping.

\textbf{Drone.} Aerial images were taken with a DJI Inspire~2~\citep{dji_inspire2} carrying a Zenmuse X5S camera~\citep{dji_zenmuse_x5s} with a 45~mm lens (DJI Technology Co., Shenzhen, China). The drone was flown manually at about 6~m above the ground in a near-circular orbit around the plots, with the camera tilted about 20\textdegree{} below the horizontal to see both the top and the sides of the canopy. Video was recorded, and frames were extracted from it for pose estimation and reconstruction. About 300 frames per session were kept after filtering on sharpness, contrast, entropy, and edge density, and this filtering removed frames with motion blur or poor exposure.

\textbf{360\textdegree{} ground robot.} Omnidirectional video was recorded with an Insta360~X4 camera~\citep{insta360_x4} mounted on a TerraSentia field robot~\citep{earthsense_terrasentia}, which was driven manually along a square path around each plot. Frames were extracted at uniform intervals along the path. The upper parts of the equirectangular frames, which show mostly sky, were cropped, and each frame was then converted into eight perspective views (\subfigref{fig:PlatformPath}{B}) to reduce the distortion of spherical projection and make feature matching more reliable. The camera sat close to the ground, so the frames show low-angle views of stems and lower leaves that are not visible from the air. Because the field of view is wide, however, soil and sky occupy much of the frame, and a plant covers a smaller part of the image than in the drone or handheld views. The field surface was also uneven: like most agricultural fields, it had ridges, clods, and wheel tracks. Because the robot is small and light, these irregularities made the camera shake and tilt as the robot moved, and the resulting shaking and tilting introduced motion blur and frame-to-frame instability into the video.

\subsection{Reconstruction Methods}
\label{sec:recon}

\begin{figure}[t!]
    \centering

    \includegraphics[width=0.90\linewidth,height=0.17\textheight,keepaspectratio]{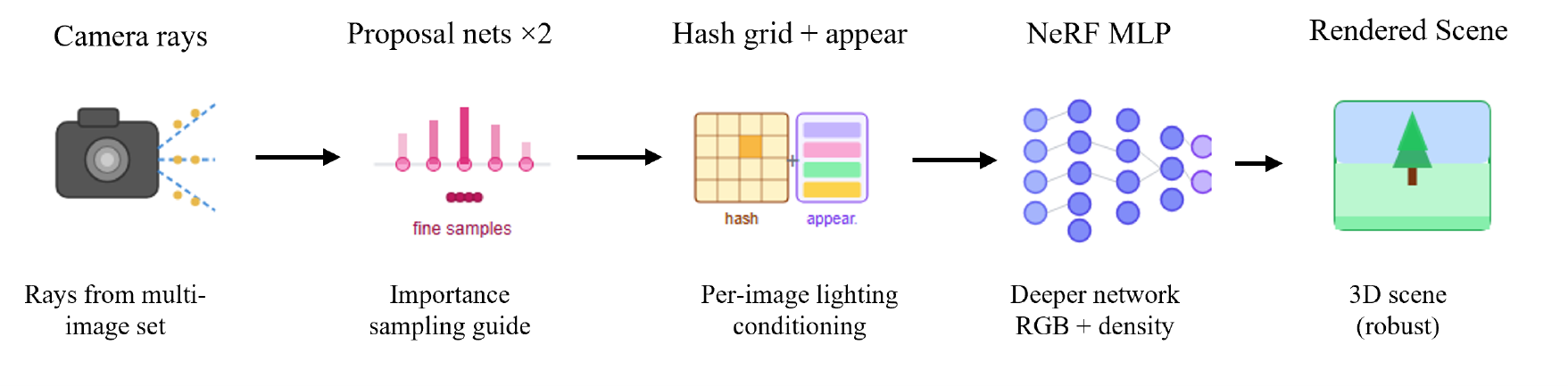}
    \par\smallskip
    \textbf{(A)}

    \par\vspace{0.5em}

    \includegraphics[width=0.90\linewidth,height=0.17\textheight,keepaspectratio]{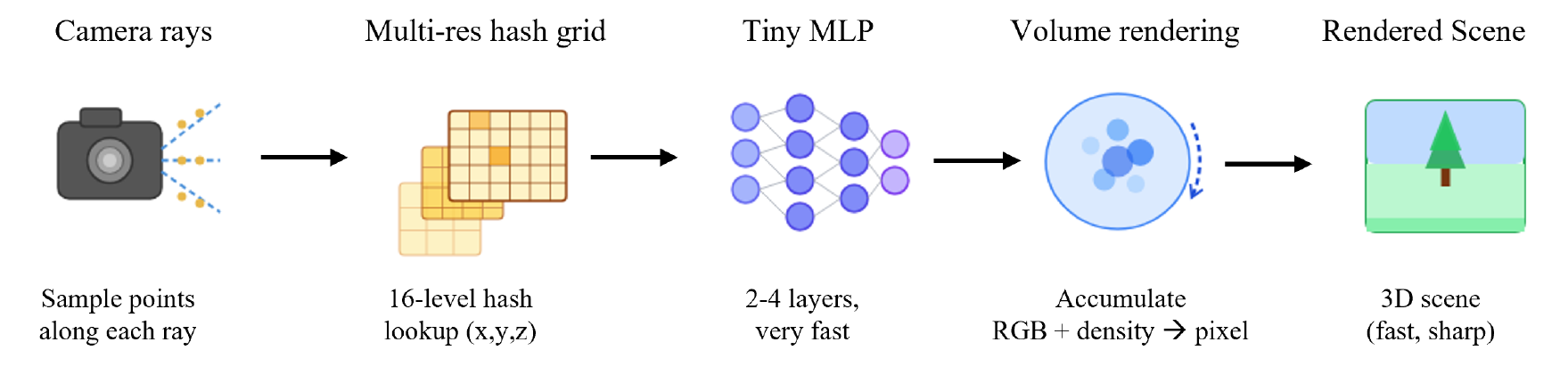}
    \par\smallskip
    \textbf{(B)}

    \par\vspace{0.5em}

    \includegraphics[width=0.90\linewidth,height=0.17\textheight,keepaspectratio]{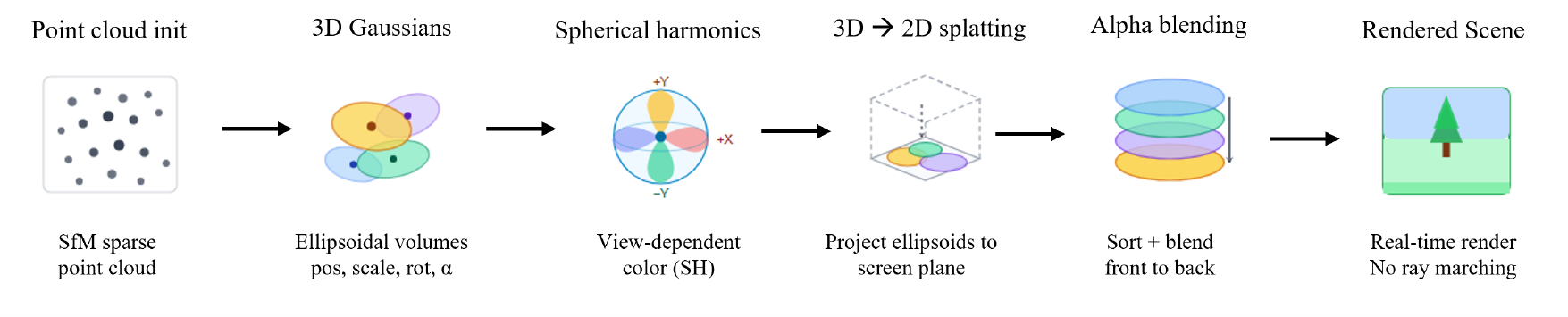}
    \par\smallskip
    \textbf{(C)}

    \par\vspace{0.5em}

    \includegraphics[width=0.90\linewidth,height=0.17\textheight,keepaspectratio]{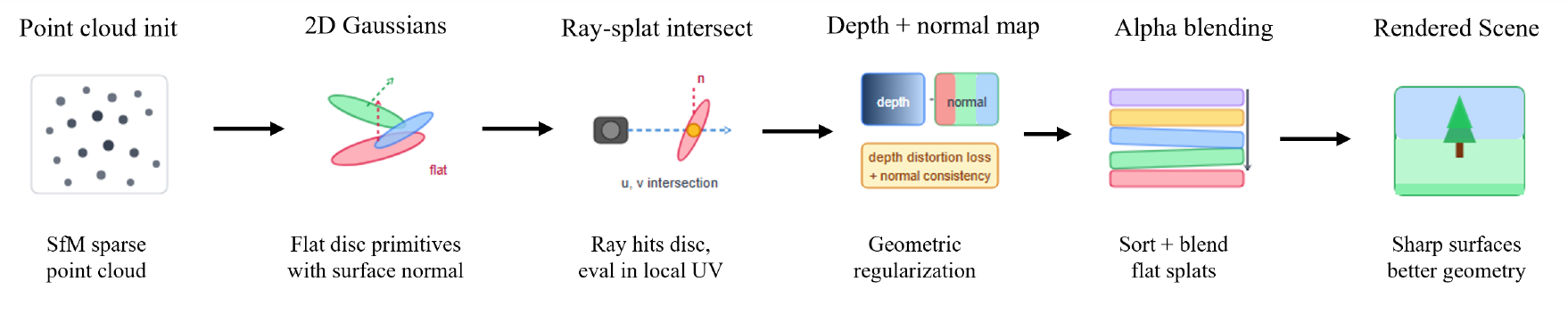}
    \par\smallskip
    \textbf{(D)}

    \caption{The four reconstruction methods. \textbf{(A)} Nerfacto: proposal networks guide importance sampling, and a hash grid combined with per-image appearance embeddings conditions the NeRF MLP. \textbf{(B)} Instant-NGP: points sampled along each camera ray query a 16-level multiresolution hash grid and a small MLP of two to four layers, and color and density are accumulated by volume rendering. \textbf{(C)} 3DGS: ellipsoidal Gaussians initialized from the sparse SfM points are parameterized by position, scale, rotation, opacity, and spherical harmonic color, and are rendered by alpha-blending depth-sorted splats onto the image plane. \textbf{(D)} 2DGS: flat discs with explicit surface normals, initialized from the sparse SfM points, are rendered by ray-disc intersection in local coordinates, with depth distortion and normal consistency losses acting on geometry.}
    \label{fig:methods}
\end{figure}

The four methods represent the two families described in \secref{sec:intro}, with two methods in each (\figref{fig:methods}). Nerfacto and Instant-NGP are both implicit radiance fields and differ mainly in how the field is encoded and conditioned. 3DGS and 2DGS both use explicit Gaussian primitives and differ in whether the primitives are constrained to lie on surfaces.

The camera poses required by the four methods were estimated using COLMAP, which runs incremental SfM with feature extraction, feature matching, and bundle adjustment to recover camera intrinsics, extrinsics, and a sparse point cloud~\citep{schonberger2016sfm, schonberger_pixelwise_2016}. We used the COLMAP workflow in Nerfstudio for Nerfacto and Instant-NGP, and we used the COLMAP pipeline provided with Gaussian Splatting for 3DGS and 2DGS. For a given platform, species, and date, the four methods were trained on the same processed images. For geometry extraction, the models of a dataset were then rendered from a common set of aligned, board-scaled cameras (\secref{sec:common-representation}), so that the extraction was the same for the four methods.

\textbf{Nerfacto.} Nerfacto is the default method in Nerfstudio~\citep{tancik_nerfstudio_2023}. It combines proposal network sampling, multiresolution hash encoding, per-image appearance embeddings that account for illumination changes between images, and scene contraction for unbounded outdoor scenes (\subfigref{fig:methods}{A}). We used the default Nerfstudio settings, with near and far planes of 0.05 and 15.0~m to match the capture geometry of the drone, and with camera pose optimization turned off so that the COLMAP poses were kept unchanged.

\textbf{Instant-NGP.} Instant-NGP stores spatial features in a multiresolution hash table and decodes them with a small MLP~\citep{muller_instant_2022}, so its training time and memory use are lower than those of the original NeRF~\citep{mildenhall_nerf_2021} (\subfigref{fig:methods}{B}). We used the Nerfstudio implementation with default settings and, for the drone data, the same near and far planes as for Nerfacto.

\textbf{3D Gaussian Splatting.} 3DGS represents the scene with anisotropic 3D Gaussians, each with a position, a covariance, an opacity, and spherical harmonic coefficients for view-dependent color, and initializes the Gaussians from the SfM points and optimizes them by differentiable rasterization with densification and pruning~\citep{kerbl_3d_2023} (\subfigref{fig:methods}{C}). Because the Gaussians do not have a surface orientation, their centers do not necessarily lie on scene surfaces and are too sparse for comparison with a dense reference~\citep{guedon_sugar_2024, stuart_highfidelity_2025}, so geometry was extracted by the common procedure of \secref{sec:common-representation} and not from the Gaussian centers. We used the standard 3DGS training settings, with densification and pruning parameters fixed across datasets.

\textbf{2D Gaussian Splatting.} 2DGS replaces the 3D ellipsoids with flat 2D discs, each with an explicit surface normal, and renders them by ray-disc intersection, so depth and normal maps are produced directly~\citep{Huang2DGS2024}. A depth distortion loss concentrates the discs along each ray, and a normal consistency loss aligns the disc normals with the normals of the rendered depth map (\subfigref{fig:methods}{D}). We used the standard 2DGS training settings, with densification and pruning parameters fixed across datasets.

\subsection{Metric Scale}
\label{sec:scaling}

The traits in this study depend on the reconstructions having correct physical units. SfM recovers a scene only up to an unknown scale, so a reconstruction does not have physical units until an object of known size is found in it~\citep{schonberger2016sfm}. We used six fiducial boards placed on the soil as objects of known size. The boards were about 30~cm on a side and had unique ArUco-style patterns of colored cells. The six boards were measured with a tape, and these measured sizes were used for scaling. Several boards had lost the black outer border required by standard ArUco detection~\citep{garrido-jurado_automatic_2014}, so the boards were instead identified from their full cell patterns. A detection was kept only if its pattern matched exactly one of the six boards.

\textbf{Drone.} In each drone dataset, the four corners of a detected board were triangulated from the views in which the board was detected, using the COLMAP cameras of that dataset. The ratio of the measured to the reconstructed side length gave one scale factor per board, and the scale of the dataset was the median over its boards. Three to five boards were found in each of the six drone datasets, and the coefficient of variation of the scale across boards was 0.91 to 1.54\%. Because area scales with the square of the linear scale, this scale variation corresponds to about 2 to 3\% in area, and less in height.

\textbf{360\textdegree{} robot.} The same board procedure as for the drone was applied. The boards were seen in fewer views than from the drone (12 to 66 views, against 37 to 256), and one or two boards were recovered per dataset; one mungbean dataset without a usable board was scaled from the 0.91~m spacing of the planting grid, with an uncertainty of about 3\%. The boards lie flat on the soil and therefore fix the horizontal scale of the 360\textdegree{} reconstructions. The vertical scale is constrained less well, because the robot moves the camera in a nearly horizontal plane, and self-calibration with separately estimated horizontal and vertical focal lengths cannot, under this motion, distinguish a vertical stretch of the scene from a change in the estimated vertical focal length (\secref{sec:disc-platform} and Supplementary Methods). We therefore compare 360\textdegree{} projected canopy area with the drone area directly and report 360\textdegree{} heights as uncorrected values.

\textbf{Handheld.} A handheld reconstruction contains a board only when one lay close enough to the plant to appear in the images. Boards were found in 33 of the 49 handheld captures (the 47 live plant-dates plus two unanalyzed captures of the senescent plant M5). Because the boards were usually visible in only a short run of consecutive images, scale was computed from single images rather than by triangulation. In each image, the board pose was estimated from its four corners and measured size~\citep{collins_infinitesimal_2014}, and the scale of the capture was obtained by comparing this pose with the sparse SfM points on and around the board. This single-image scale agreed with triangulation to within 2.3\% in six of the seven captures in which a board was seen from enough views to triangulate, and where two or more boards were visible in a capture, their scales agreed to within 1 to 4\%. As an additional check, the camera path implied by the scale had to match the 0.5 to 1~m capture distance, and two captures that failed this check were excluded. In total, 24 of the 47 live plant-dates have a metric handheld reconstruction: 5 at DC1, 6 at DC2, and 13 at DC3. The acceptance rules for single images and captures are given in the Supplementary Methods.

\subsection{Geometry Extraction}
\label{sec:common-representation}

\begin{figure}[t!]
    \centering
    \includegraphics[width=\textwidth,height=0.78\textheight,keepaspectratio]{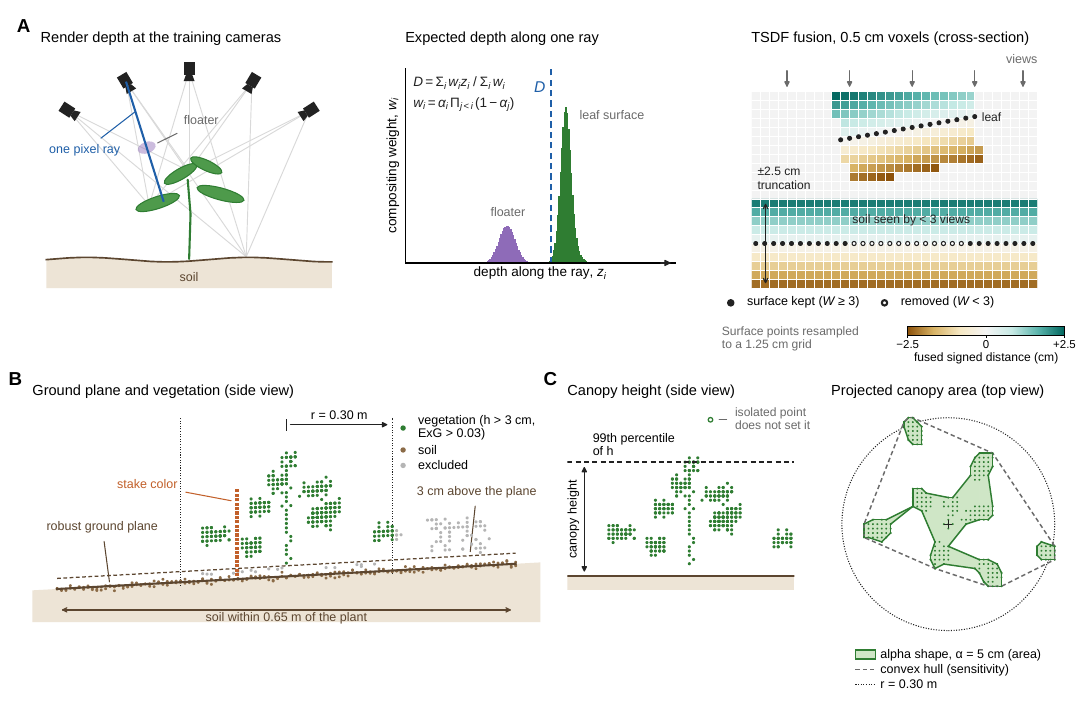}
    \caption{From a trained model to canopy traits. Schematic with synthetic geometry; the parameters shown are those used in the analysis. \textbf{(A)} The models are rendered at the training cameras, and the expected depth $D$ along each pixel ray, converted to centimeters with the board scale, is fused into a TSDF volume (0.5~cm voxels, 2.5~cm truncation). Surface points are taken at the zero crossings of the fused field where at least $W$ views contributed ($W \geq 3$ main; 20 and 50 sensitivity) and resampled to a 1.25~cm grid. \textbf{(B)} A robust ground plane is fitted to the soil within 0.65~m of each plant, and vegetation is taken as points more than 3~cm above it, with an excess-green index above 0.03, not stake-colored, within 0.30~m of the plant position. \textbf{(C)} Canopy height is the 99th percentile of vegetation height above the plant's ground, and projected canopy area is the area of the 2D alpha shape ($\alpha = 5$~cm) of the vegetation projected onto that ground; the convex hull, which spans gaps between leaves, is kept as a sensitivity measure.}
    \label{fig:trait_extraction}
\end{figure}

Even after metric scaling, the four methods do not produce the same kind of output. Nerfacto and Instant-NGP store the scene as a continuous density field, 3DGS stores it as a set of 3D Gaussians, and 2DGS stores it as a set of flat 2D discs. These representations are not point clouds of the plant surface. The point clouds that can be exported from the frameworks are also not equivalent: the radiance-field methods export points sampled where the density exceeds a chosen threshold, whereas the point cloud saved with a Gaussian model is the sparse SfM initialization, not the optimized geometry. To compare all methods on the same basis, we converted the trained models into surface point clouds with one procedure, applied to all platforms, methods, species, and dates (\figref{fig:trait_extraction}).

Each model was rendered from the training cameras, producing a color image and an expected depth map
\begin{equation}
D = \frac{\sum_i w_i z_i}{\sum_i w_i}, \qquad w_i = \alpha_i \prod_{j<i} (1 - \alpha_j),
\end{equation}
where $\alpha_i$ is the opacity of the $i$-th contribution along the pixel ray in front-to-back order and $w_i$ is its compositing weight. For 2DGS, $z_i$ is the depth at which the ray meets each disc. For the 3DGS models, which were rendered with gsplat~\citep{ye_gsplat_2024}, $z_i$ is the camera-space depth of each Gaussian center. For Nerfacto and Instant-NGP, $z_i$ is the depth of each sample along the ray, with weights from the predicted density. The depth maps were converted to centimeters with the board scale of the dataset (\secref{sec:scaling}) and fused into a truncated signed distance function (TSDF) volume~\citep{curless_volumetric_1996} with 0.5~cm voxels and a 2.5~cm truncation distance, using the GPU implementation in Open3D~\citep{zhou_open3d_2018}. Fusion was limited to a box around the plot for the drone and 360\textdegree{} datasets, and around the plant and its surrounding soil for the handheld datasets. The fusion support $W$ of a voxel is the number of views that contributed to it. Surface points were taken at the zero crossings of the fused field where $W \geq 3$ for the main analysis, and where $W \geq 20$ and $W \geq 50$ as a sensitivity analysis, because surfaces with low fusion support are the most likely to be artifacts. The points were then resampled to a common 1.25~cm grid.

Before fusion, the rendering cameras of the models were checked against the cameras of the board-scaled model of the same dataset. Where they differed, a similarity transform estimated from corresponding camera centers was applied, with a residual of at most 0.4~cm for the drone and below 1\% of the camera path radius for the handheld datasets; for the 360\textdegree{} datasets, all methods already used the same cameras. As a result, all methods of a dataset were rendered at the same cameras and on the same scale, and the extraction itself was identical across methods. The procedure standardizes the conversion of rendered depth into surface points but not the depth predicted by the models, so the comparisons measure differences in predicted depth.

\subsection{Photometric Quality}
\label{sec:2d-metrics}

Photometric quality is the agreement between the color images rendered by a trained model and the images of the scene held out from training, and it is the standard measure for evaluating neural reconstruction methods. The images of each dataset were split into training and test sets in an 80/20 ratio, and the views rendered at the test cameras were compared with the held-out images using three metrics. The peak signal-to-noise ratio (PSNR) measures pixel-level agreement~\citep{hore2010image}:
\begin{equation}
\text{PSNR} = 10 \cdot \log_{10} \left( \frac{\text{MAX}_I^2}{\text{MSE}} \right),
\end{equation}
where $\text{MAX}_I$ is the maximum pixel value (255 for 8-bit images) and MSE is the mean squared error between the rendered and the held-out image. The structural similarity index (SSIM) compares local luminance, contrast, and structure and ranges from 0 to 1, with 1 indicating identical images~\citep{wang2004image}. The learned perceptual image patch similarity (LPIPS) compares the two images through the features of a pretrained VGG network, computed over local image patches, and agrees more closely with human judgments of image quality than PSNR and SSIM~\citep{Zhang_2018_CVPR}. Higher PSNR and SSIM and lower LPIPS indicate better quality.

\subsection{Geometric Agreement}
\label{sec:3d-metrics}

To test the plant surfaces of the drone and 360\textdegree{} reconstructions against those of the close-range handheld reconstructions, we compared their vegetation point clouds plant by plant. This comparison used the 24 plant-dates with a metric handheld reconstruction (13 soybean and 11 mungbean). For each plant-date, the handheld 2DGS reconstruction was used as the reference, and the drone and 360\textdegree{} methods were compared with it. The one exception was soybean S3 at DC2, which did not have a handheld Gaussian model, so its handheld Nerfacto reconstruction was used instead. Because a 2DGS reference could favor the drone 2DGS reconstructions, the comparison was repeated with handheld Nerfacto as the reference for all plant-dates. This change of reference was possible because the handheld 2DGS, 3DGS, and Nerfacto reconstructions agreed closely with each other (\secref{sec:res-crossplatform}).

Both the evaluated and the reference clouds were the $W \geq 3$ clouds on the 1.25~cm grid, reduced to vegetation within 0.30~m of the plant position with the rules used for the traits (\secref{sec:traits}). Restricting the comparison to vegetation prevents the soil, which is easy to reconstruct and covers most of the area around a plant, from raising the agreement.

Both clouds are in centimeters, so only a rigid placement is required and the scale is not estimated. Each cloud was first leveled on its own soil (Supplementary Methods), and the handheld plant was placed on the evaluated plant. The heading was then found by a sweep in 5\textdegree{} steps, and the horizontal position and heading were refined by the iterative closest point (ICP) algorithm~\citep{besl1992method} on the vegetation points, with height fixed and correspondences limited to 6~cm. The same procedure was applied to every comparison. The procedure exactly recovered the placement of reference copies rotated by 40\textdegree{} and shifted by 7.8~cm, and the median residual after alignment was 2.9~cm for both platforms. Because alignment was optimized on the vegetation, the reported F1 values quantify geometric agreement after rigid alignment rather than the accuracy of the original plant placement.

Agreement was measured at a distance threshold $\tau$ with three metrics~\citep{knapitsch2017tanks, schops2017multi}. Let $P$ be the set of reference (handheld) points and $\hat{P}$ the set of evaluated points. Precision (\eqnref{eq:precision}) is the fraction of evaluated points that lie within $\tau$ of the reference:
\begin{equation}
\text{P}(\tau) = \frac{1}{|\hat{P}|} \sum_{\hat{p} \in \hat{P}} \mathbf{1}\left[ \min_{p \in P} \|\hat{p} - p\|_2 \leq \tau \right].
\label{eq:precision}
\end{equation}
Recall (\eqnref{eq:recall}) is the fraction of reference points that lie within $\tau$ of the evaluated cloud, that is, the part of the reference plant covered by the evaluated cloud:
\begin{equation}
\text{R}(\tau) = \frac{1}{|P|} \sum_{p \in P} \mathbf{1}\left[ \min_{\hat{p} \in \hat{P}} \|p - \hat{p}\|_2 \leq \tau \right].
\label{eq:recall}
\end{equation}
F1 (\eqnref{eq:f1}) is the harmonic mean of precision and recall:
\begin{equation}
\text{F1}(\tau) = \frac{2 \, \text{P}(\tau) \, \text{R}(\tau)}{\text{P}(\tau) + \text{R}(\tau)}.
\label{eq:f1}
\end{equation}
Nearest-neighbor distances were computed using a $k$-d tree.

We used $\tau = 5$~cm as the primary tolerance and 2.5~cm as a stricter one, and used the same two values for every platform and method, rather than choosing a threshold for each configuration. The primary tolerance is four times the 1.25~cm grid spacing and twice the 2.5~cm TSDF truncation distance, and it also allows for the uncertainty of the platforms' board scales (mean F1 over thresholds from 0.5 to 10~cm and F1 curves in \tabref{tab:prf_supp} and Figure~S1).

The comparison was made in 3D, using all three coordinates, and in plan view, using only the horizontal coordinates; the plan-view comparison measures the agreement of the plant footprints and ignores height. The drone was evaluated both ways, and the 360\textdegree{} platform was evaluated in plan view in the main analysis, because its vertical scale is not fixed by the boards (\secref{sec:scaling}); its 3D results are given in \tabref{tab:prf_supp}. Precision, recall, and F1 were computed separately for each plant-date and then summarized by the median and interquartile range (IQR) over plant-dates, for each platform, method, and species. All 24 plant-dates were included for every method, even when the evaluated reconstruction failed the plant tests of \secref{sec:traits}. If a method did not reconstruct vegetation at a plant, its recall and F1 for that plant-date were set to zero.

\subsection{Canopy Trait Extraction}
\label{sec:traits}

The surface point clouds described above were used to measure two traits per plant: canopy height and projected canopy area (\subfigref{fig:trait_extraction}{C}). Both traits were extracted from the fused clouds of \secref{sec:common-representation}, for all platforms, methods, dates, and fusion-support thresholds. The extraction parameters were held fixed across these configurations and are listed in \tabref{tab:trait_params}.

\textbf{Plant positions and ground.} In the drone and 360\textdegree{} reconstructions, plant positions come from the $3 \times 3$ planting grid of each plot. The drone grid was positioned from the ground control target in the empty center cell of the soybean plot and, for mungbean, from the known gap between the plots, and it was fitted once per drone reconstruction and used unchanged for every method and fusion-support threshold. For the 360\textdegree{} reconstructions, the drone grid of the same date was transferred through the targets visible in both, again once per dataset for all methods and thresholds. A handheld reconstruction contains a single plant, which was located from its vegetation near the center of the camera path. The ground was fitted separately for each plant as a robust plane through the soil within 0.65~m of the plant position, because a single plane per plot did not follow the soil across the mungbean plot, and all heights are measured perpendicular to this plane. The grid placement, its validation, and the ground fit are described in the Supplementary Methods.

\textbf{Vegetation and plant acceptance.} Vegetation points are those more than 3~cm above the plant's ground, with an excess-green index $\mathrm{ExG} = 2g - r - b$, computed on chromatic coordinates~\citep{woebbecke_color_1995}, above 0.03, not having the color of the plant stakes, and within 0.30~m of the plant position. A plant is measured only if its vegetation occupies at least 60 voxels, its centroid lies within 0.25~m of the plant position, and the lowest decile of its vegetation heights is at most 10~cm above the ground. The last condition checks that the vegetation is attached to the ground and thereby separates a plant from a sheet of floating artifact, regardless of plant size. Apart from the 60-voxel minimum, we avoided tests whose threshold depends on plant size, because in a growth study such a test removes plants preferentially at one end of the size range and biases the growth trend. A plant that fails the tests is recorded as not measured rather than as zero, and the number of plants measured is reported for every configuration.

\textbf{Trait definitions.} Canopy height is the 99th percentile of the vegetation heights above the plant's ground; the percentile is used instead of the maximum so that a few isolated points above the canopy do not determine the value. Projected canopy area is the area of the 2D alpha shape~\citep{edelsbrunner_shape_1983} of the vegetation points projected onto the plant's ground plane, computed as the summed area of the Delaunay triangles whose circumradius is below $\alpha = 5$~cm (Supplementary Methods). The alpha shape follows the outline of the foliage without spanning the gaps between leaves, whereas a convex hull would span these gaps and inflate the area of the open mungbean canopy, so the convex hull area is reported only as a sensitivity measure. Because area is computed from the vegetation within 0.30~m of the plant position, it is a radius-bounded projected canopy area rather than the area of the whole plant: at DC2 and DC3, the larger soybean canopies extended beyond 0.30~m, and by DC3 some had closed across the 0.91~m row. Values at a radius of 0.45~m are reported as a sensitivity measure, and height and plant acceptance are always based on the 0.30~m points.

\textbf{Reliability measures.} Reliability here means that the same plant is measured consistently under changes that should not alter the trait. The reliability measures below can reveal an unreliable reconstruction, but they cannot show that a measured value is correct. Five measures are reported for each platform and method:
\begin{enumerate}
    \item \textbf{Geometry check:} the fused surface over a board is compared with the triangulated board plane, and the lowest reconstructed surface is compared with the soil.
    \item \textbf{Coverage:} the number of the 47 live plant-dates that pass the plant tests.
    \item \textbf{Fusion stability:} the median change of each trait at $W \geq 20$ and $W \geq 50$ relative to $W \geq 3$, over the plants measured at both thresholds, read together with coverage at each threshold.
    \item \textbf{Growth consistency:} the number of date pairs (DC1 to DC2, or DC2 to DC3) in which the trait of a plant measured on both dates increased, a pattern that is not imposed by the extraction; these counts are descriptive and are not used to rank methods.
    \item \textbf{Agreement:} the coefficient of variation (CV) across methods for the same plant-date and platform, and the ratio of the 360\textdegree{} and handheld values to the drone value from the same method.
\end{enumerate}
Because scale is traceable to the measured boards (\secref{sec:scaling}) rather than to another reconstruction, a relative scale uncertainty enters height once and area twice.

\section{Results}
\label{sec:results}
The results are presented in four parts, following the order of the analysis. We first compare rendered image quality across methods and platforms (\secref{sec:res-2d}). We then test the drone and 360\textdegree{} geometry against the close-range handheld reference (\secref{sec:res-3d}). Next, we examine the coverage and stability of the drone canopy traits obtained with each method (\secref{sec:drone-traits}). Finally, we compare the traits obtained from the three platforms for the same method (\secref{sec:res-crossplatform}).

\subsection{Rendered Image Quality}
\label{sec:res-2d}

Rendered image quality is the measure most often used to compare neural reconstruction methods, so we report it first. \tabref{tab:2d_metrics} lists PSNR, SSIM, and LPIPS by method, platform, and species, averaged over the three dates. On the drone and 360\textdegree{} platforms, image quality was higher for the Gaussian methods than for the radiance-field methods, with the largest differences in SSIM and LPIPS, and the mungbean scores of drone 3DGS were the best overall. On the handheld platform, the Gaussian reconstructions had higher PSNR and SSIM, whereas the radiance-field reconstructions had similar or lower LPIPS.


\begin{figure}[t!]
    \centering

    \panellabel{0.95\textwidth}{A}
    \includegraphics[
        width=0.95\textwidth,
        trim={0in 0in 0in 0.6in},
        clip,height=0.17\textheight,keepaspectratio]{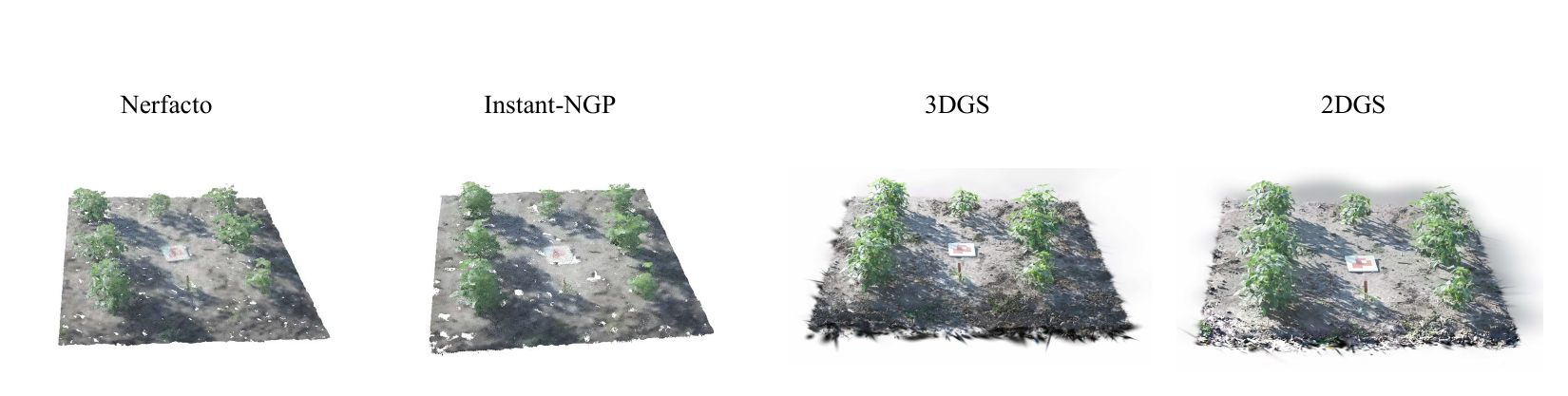}
    \panellabel{0.95\textwidth}{B}
    \includegraphics[
        width=0.95\textwidth,
        trim={0in 0in 0in 0.5in},
        clip,height=0.17\textheight,keepaspectratio]{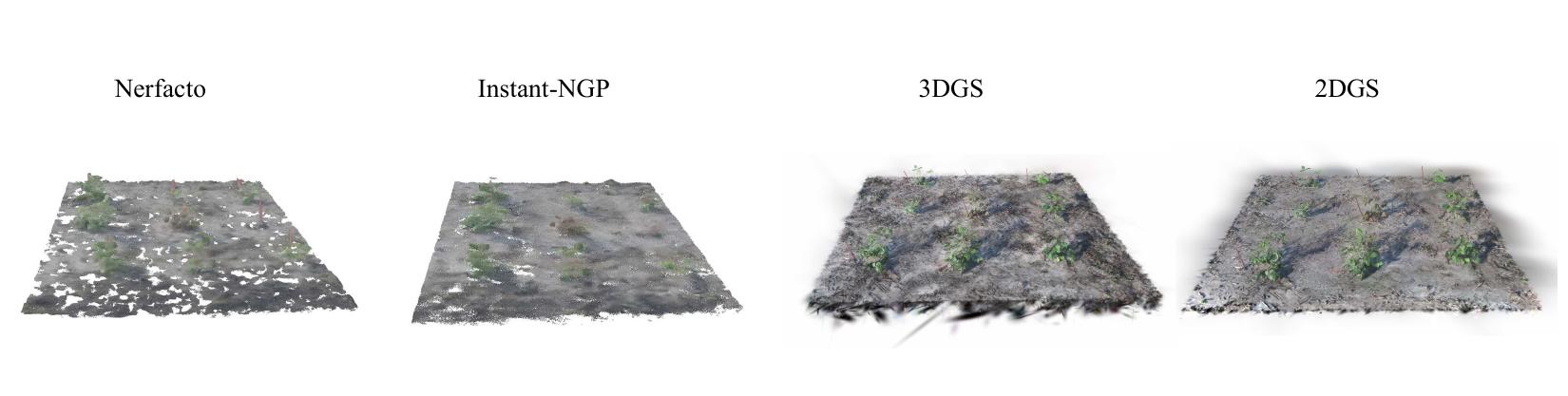}
    \panellabel{0.95\textwidth}{C}
    \includegraphics[
        width=0.95\textwidth,
        trim={0in 0in 0in 0.5in},
        clip,height=0.17\textheight,keepaspectratio]{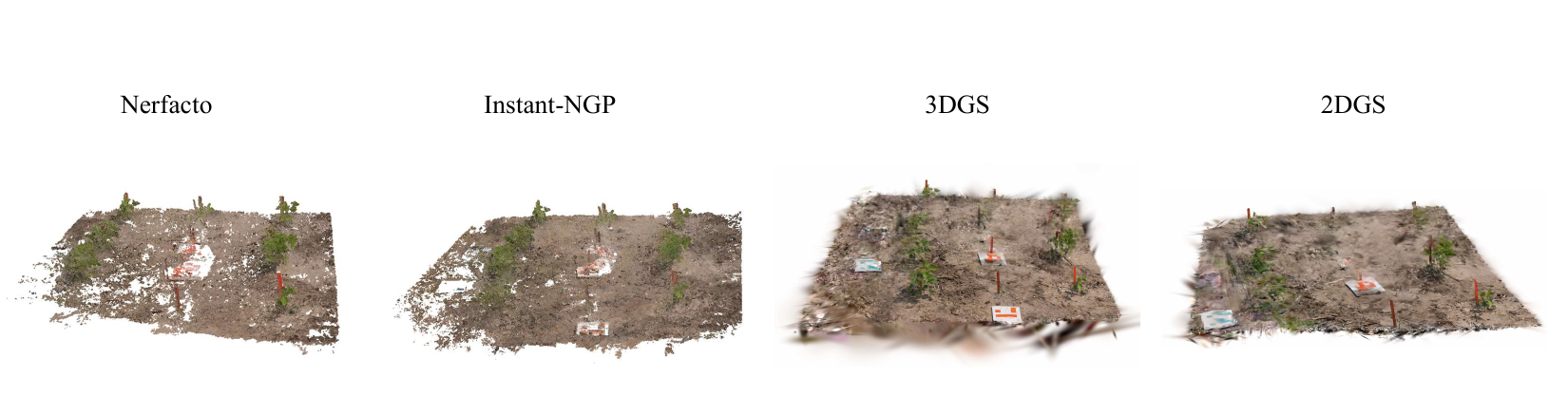}
    \panellabel{0.95\textwidth}{D}
    \includegraphics[
        width=0.95\textwidth,
        trim={0in 0in 0in 0.5in},
        clip,height=0.17\textheight,keepaspectratio]{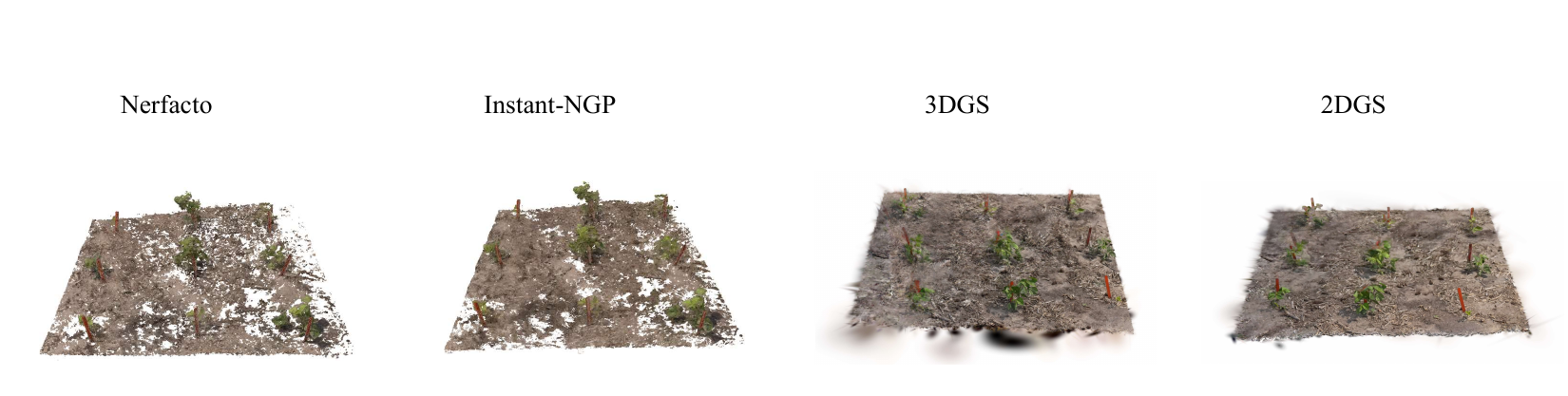}
    \caption{Plot-level reconstructions (columns: Nerfacto, Instant-NGP, 3DGS, 2DGS). \textbf{(A)} Drone, soybean, DC2. \textbf{(B)} Drone, mungbean, DC2. \textbf{(C)} 360\textdegree{} robot, soybean, DC1. \textbf{(D)} 360\textdegree{} robot, mungbean, DC1. Reconstructions of the other dates are shown in the Supplementary Material.}

    \label{fig:plot_level}
\end{figure}

The plot-level reconstructions show the same difference between the Gaussian and the radiance-field methods. On the drone, the 3DGS and 2DGS reconstructions showed individual soybean plants with sharp leaves, whereas the leaves were less sharp in the Nerfacto and Instant-NGP reconstructions (\subfigref{fig:plot_level}{A}). The difference was larger for the small mungbean plants, which were clearly visible in the Gaussian reconstructions but hard to distinguish from the soil in the radiance-field reconstructions (\subfigref{fig:plot_level}{B}). On the 360\textdegree{} platform, the radiance-field reconstructions contained gaps and broken edges, whereas the Gaussian reconstructions formed a continuous surface that became blurred toward the edges of the plot (\subfigsref{fig:plot_level}{C}{D}).

\begin{table}[t!]
\centering
\small
\setlength{\tabcolsep}{5pt}
\renewcommand{\arraystretch}{1.15}
\caption{Photometric quality on held-out views (PSNR\,$\uparrow$ in dB, SSIM\,$\uparrow$, LPIPS\,$\downarrow$) by method, platform, and species, averaged over the three dates. \textbf{Bold} marks the best value in each column among the field platforms (drone and 360\textdegree{}). Handheld values are given for context and are not part of the comparison.}
\label{tab:2d_metrics}
\begin{adjustbox}{max width=\linewidth,max totalheight=0.85\textheight}
\begin{tabular}{llcccccc}
\toprule
\multirow{2}{*}{Method} & \multirow{2}{*}{Platform}
& \multicolumn{2}{c}{PSNR\,$\uparrow$}
& \multicolumn{2}{c}{SSIM\,$\uparrow$}
& \multicolumn{2}{c}{LPIPS\,$\downarrow$} \\
\cmidrule(lr){3-4}
\cmidrule(lr){5-6}
\cmidrule(lr){7-8}
& & Soybean & Mungbean & Soybean & Mungbean & Soybean & Mungbean \\
\midrule
\multirow{3}{*}{Nerfacto}
& Drone          & 18.0 & 20.6 & 0.141 & 0.274 & 0.587 & 0.566 \\
& 360\textdegree{} & 18.3 & 18.8 & 0.389 & 0.318 & 0.360 & 0.354 \\
& Handheld       & 20.5 & 19.4 & 0.451 & 0.458 & 0.250 & 0.237 \\
\midrule
\multirow{3}{*}{Instant-NGP}
& Drone          & 20.3 & 23.7 & 0.377 & 0.540 & 0.492 & 0.423 \\
& 360\textdegree{} & 19.7 & 20.3 & 0.472 & 0.429 & 0.366 & 0.351 \\
& Handheld       & 22.5 & 22.2 & 0.640 & 0.677 & 0.282 & 0.251 \\
\midrule
\multirow{3}{*}{3DGS}
& Drone          & 24.2 & \textbf{31.1} & 0.666 & \textbf{0.928} & 0.245 & \textbf{0.093} \\
& 360\textdegree{} & 24.4 & 25.4 & 0.744 & 0.798 & 0.275 & 0.214 \\
& Handheld       & 23.6 & 22.5 & 0.741 & 0.743 & 0.262 & 0.261 \\
\midrule
\multirow{3}{*}{2DGS}
& Drone          & \textbf{27.6} & 29.3 & \textbf{0.891} & 0.900 & \textbf{0.134} & 0.130 \\
& 360\textdegree{} & 23.6 & 24.5 & 0.720 & 0.767 & 0.316 & 0.256 \\
& Handheld       & 23.6 & 22.5 & 0.751 & 0.751 & 0.271 & 0.265 \\
\bottomrule
\end{tabular}
\end{adjustbox}
\end{table}

The metrics are computed on each platform's own held-out views, so they measure the agreement between a method's rendered views and the images of that platform, rather than the platform's ability to capture the plant; for example, the drone Gaussian reconstructions scored higher than the handheld reconstructions on several metrics. Between the field platforms, the drone scores were higher than the 360\textdegree{} scores for 2DGS on every metric and for 3DGS on mungbean. For the Gaussian methods, the mungbean scores were generally higher than the soybean scores, although geometric agreement with the handheld reference was lower for mungbean (\secref{sec:res-3d}). Scores also changed between dates for both families; the largest change was in the soybean scores of drone 3DGS, which were much lower at DC1 than at DC2 and DC3 (\tabref{tab:2d_by_date}). In summary, rendered image quality was highest for the Gaussian methods, particularly on the drone.

\subsection{Geometric Agreement with the Handheld Reference}
\label{sec:res-3d}

\begin{figure}[t!]
    \centering

    \panellabel{0.98\textwidth}{A}
    \includegraphics[width=0.98\textwidth,height=0.34\textheight,keepaspectratio]{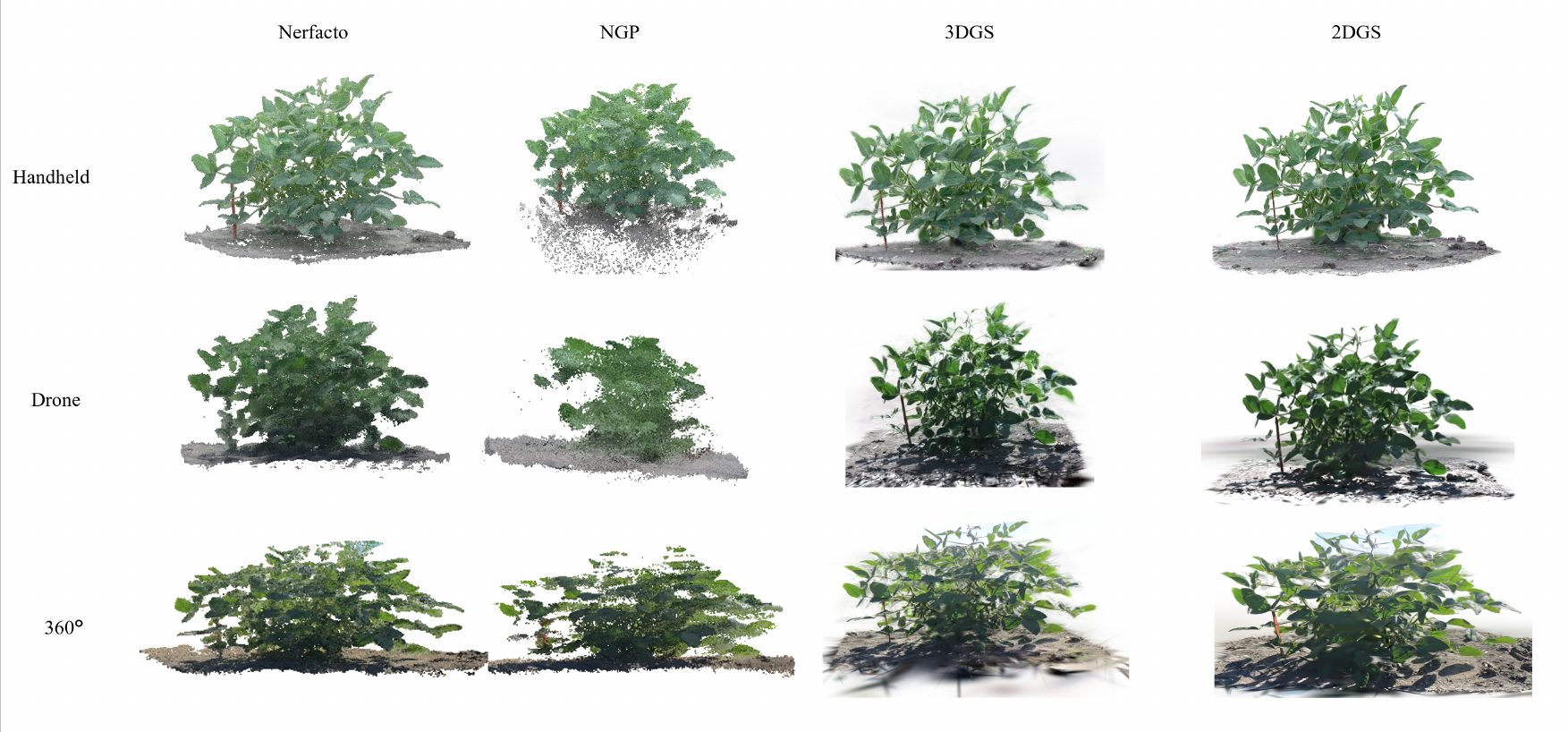}

    \par\vspace{0.6em}

    \panellabel{0.98\textwidth}{B}
    \includegraphics[width=0.98\textwidth,height=0.34\textheight,keepaspectratio]{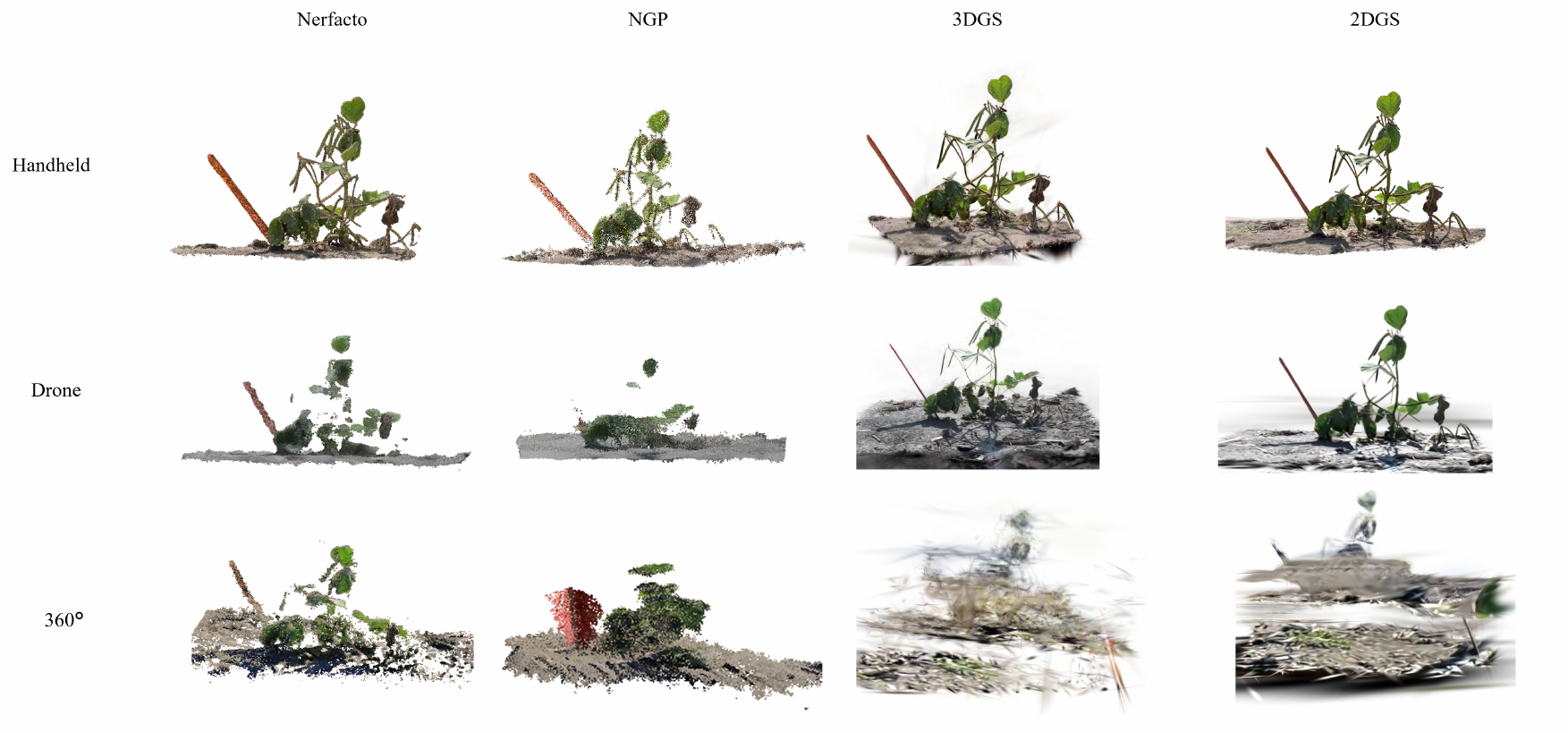}

    \caption{Qualitative comparison of reconstruction methods and imaging platforms at DC3: a plant reconstructed from the platforms (handheld, drone, 360\textdegree{}) and methods (Nerfacto, Instant-NGP, 3DGS, 2DGS). \textbf{(A)} Soybean. \textbf{(B)} Mungbean.}

    \label{fig:platform_method}
\end{figure}

Good rendered images do not guarantee that the reconstructed plant has the right shape, so we next compared the geometry of the drone and 360\textdegree{} reconstructions with the close-range handheld reference. \figref{fig:platform_method} shows a soybean plant and a mungbean plant at DC3 reconstructed from the platforms and methods. The handheld reconstructions resolve individual leaves and stems. Instant-NGP is the exception: it places loose material around and below the plant, most likely because its density field spreads into the empty space around thin leaves and stems, where the field is not fully constrained by the training images. Among the field-platform reconstructions, the drone Gaussian reconstructions, particularly 2DGS, are the most complete, whereas the 360\textdegree{} Gaussian reconstructions are blurred, most visibly for the small mungbean plant.

\begin{table}[t!]
\centering
\small
\setlength{\tabcolsep}{3.5pt}
\renewcommand{\arraystretch}{1.15}
\caption{Geometric agreement with the handheld reference after rigid alignment: median precision (P), recall (R), and F1 (\%) over plant-dates at $\tau = 5$~cm, with the interquartile range of F1 in brackets and the median F1 at the strict tolerance of 2.5~cm. Plan view uses horizontal coordinates only and is not equivalent to 3D agreement; the 360\textdegree{} platform is shown in plan view because its vertical scale is not fixed by the boards. Soybean $n = 13$ and mungbean $n = 11$ plant-dates. P, R, and F1 medians are taken separately, so the tabulated F1 is not in general the harmonic mean of the tabulated P and R. A plant-date without reconstructed vegetation counts as F1 = 0.}
\label{tab:3d_metrics}
\begin{adjustbox}{max width=\linewidth,max totalheight=0.85\textheight}
\begin{tabular}{llcccccccc}
\toprule
\multirow{2}{*}{Platform} & \multirow{2}{*}{Method}
& \multicolumn{4}{c}{Soybean}
& \multicolumn{4}{c}{Mungbean} \\
\cmidrule(lr){3-6}
\cmidrule(lr){7-10}
& & P & R & F1 [IQR] & F1$_{2.5}$ & P & R & F1 [IQR] & F1$_{2.5}$ \\
\midrule
\multirow{4}{*}{Drone, 3D}
& 2DGS        & 99.5 & 95.2 & 97.5 [93.1, 99.3] & 68.8 & 87.8 & 60.0 & 66.3 [65.4, 84.3] & 44.5 \\
& 3DGS        & 95.9 & 95.7 & 96.7 [89.5, 97.3] & 71.5 & 84.7 & 90.5 & 83.8 [78.8, 90.0] & 55.4 \\
& Nerfacto    & 99.8 & 86.3 & 92.6 [87.2, 95.9] & 69.7 & 90.1 & 82.9 & 85.6 [81.2, 88.4] & 67.0 \\
& Instant-NGP & 94.6 & 36.0 & 52.2 [37.5, 76.8] & 26.0 & 66.4 & 65.2 & 63.8 [10.6, 76.0] & 32.3 \\
\midrule
\multirow{4}{*}{Drone, plan view}
& 2DGS        & 100.0 & 99.8 & 99.9 [99.2, 100.0] & 97.9 & 96.2 & 98.4 & 97.2 [93.8, 98.3] & 88.3 \\
& 3DGS        & 99.3 & 100.0 & 99.7 [98.6, 100.0] & 97.3 & 86.5 & 99.8 & 92.7 [90.0, 93.5] & 82.6 \\
& Nerfacto    & 100.0 & 95.2 & 97.5 [94.7, 99.6] & 86.3 & 90.0 & 99.5 & 92.8 [89.8, 95.9] & 79.0 \\
& Instant-NGP & 100.0 & 83.0 & 89.1 [68.2, 94.8] & 70.6 & 76.2 & 92.0 & 79.9 [66.7, 91.4] & 64.7 \\
\midrule
\multirow{4}{*}{360\textdegree{}, plan view}
& 2DGS        & 99.7 & 100.0 & 99.8 [93.4, 100.0] & 95.2 & 93.0 & 91.8 & 93.6 [85.0, 94.7] & 79.4 \\
& 3DGS        & 98.4 & 100.0 & 99.0 [97.1, 100.0] & 93.4 & 93.6 & 98.4 & 91.6 [73.3, 97.6] & 76.9 \\
& Nerfacto    & 100.0 & 100.0 & 99.4 [96.6, 100.0] & 92.1 & 98.7 & 94.2 & 89.6 [69.1, 97.7] & 75.4 \\
& Instant-NGP & 99.4 & 95.1 & 95.2 [92.7, 99.0] & 82.7 & 81.4 & 64.1 & 67.8 [45.0, 91.1] & 44.7 \\
\bottomrule
\end{tabular}
\end{adjustbox}
\end{table}

\tabref{tab:3d_metrics} gives the agreement at the primary (5~cm) and strict (2.5~cm) tolerances, pooled over the reference plant-dates. Thirteen of the 24 reference plant-dates were from DC3, so the pooled comparison is weighted toward the final collection date. For soybean, the drone reconstructions from 2DGS, 3DGS, and Nerfacto agreed closely with the reference at 5~cm (median F1 above 92\%). At 2.5~cm, their agreement dropped to about 69 to 72\% and their order changed, so these methods cannot be ranked for soybean. For mungbean, agreement was lower and the differences between the methods were larger. Median agreement was highest for Nerfacto at both tolerances, followed by 3DGS and 2DGS, and the same order held for the threshold-free mean F1 (\tabref{tab:prf_supp}). The Instant-NGP reconstructions agreed least with the reference for both species.

The F1 values did not group by method family. In the radiance-field family, F1 was among the highest for Nerfacto and lowest for Instant-NGP. In the Gaussian family, F1 was similar for 3DGS and 2DGS on soybean but higher for 3DGS on mungbean, and, as shown in \secref{sec:drone-traits}, this similar soybean agreement did not lead to similar traits. For every drone method except 3DGS on mungbean, recall was lower than precision: the reconstructed drone points were mostly close to the handheld plant, but parts of the handheld plant did not have matching drone points. Part of the low Instant-NGP agreement came from plants that were missing from its drone reconstructions. On 6 of the 24 plant-dates, its drone reconstruction lacked almost all vegetation at the plant, and on the plant-dates where it did produce a measurable plant, its agreement was much closer to that of the other methods (\tabref{tab:prf_sensitivity}).

The ranking did not depend on the choice of reference. With handheld Nerfacto as the reference instead of handheld 2DGS, the median F1 of the methods changed by only a few points, with Nerfacto still among the highest and Instant-NGP still the lowest. Agreement was lower for every method when the clouds were fused with stricter fusion support ($W \geq 50$; \tabref{tab:prf_sensitivity}).

The plan-view rows of \tabref{tab:3d_metrics} use only the horizontal positions of the points, so they measure the agreement between the plant footprints and are not equivalent to the 3D rows. Because the soybean canopy filled most of the 0.30~m measurement disc, agreement with the reference was almost complete for both field platforms at 5~cm, and at 2.5~cm the 360\textdegree{} agreement remained close to the drone agreement. For mungbean, the 360\textdegree{} agreement was slightly lower than the drone agreement at 5~cm (median F1 of 89.6 to 93.6\%, against 92.7 to 97.2\% for 2DGS, 3DGS, and Nerfacto) and lower at 2.5~cm, and Instant-NGP agreement was the lowest on both platforms. The 360\textdegree{} 3D agreement (\tabref{tab:prf_supp}) was lower than in plan view, except at DC1, when it reached 97 to 99.5\% for 2DGS, 3DGS, and Nerfacto on both species, matching or exceeding the drone agreement.

Only a few plant-dates were available per date (two to seven per species), so differences between dates are indicative only. Drone agreement for mungbean was higher at DC3 than at DC1 for 2DGS and 3DGS, whereas for Nerfacto it was already high at DC1, and drone soybean agreement for the Gaussian methods was lowest at DC2, the date at which the drone 2DGS heights were also lowest relative to the handheld reference (\secref{sec:res-crossplatform}). In summary, the drone reconstructions from 2DGS, 3DGS, and Nerfacto agreed well with the handheld reference for soybean, median agreement was highest for Nerfacto on the more open mungbean canopy, and agreement depended on the tolerance used.

\subsection{Trait Coverage and Stability on the Drone}
\label{sec:drone-traits}

\begin{figure}[t!]
    \centering

    \panellabel{0.98\textwidth}{A}
    \includegraphics[width=0.98\textwidth, trim={0cm 13.5cm 3cm 3cm}, clip,height=0.34\textheight,keepaspectratio]{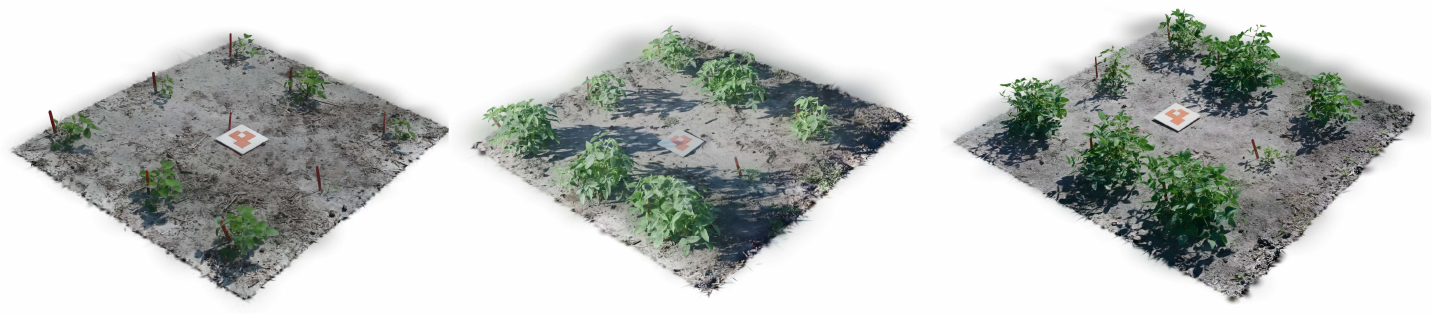}

    \par\vspace{0.6em}

    \panellabel{0.98\textwidth}{B}
    \includegraphics[width=0.98\textwidth,height=0.34\textheight,keepaspectratio]{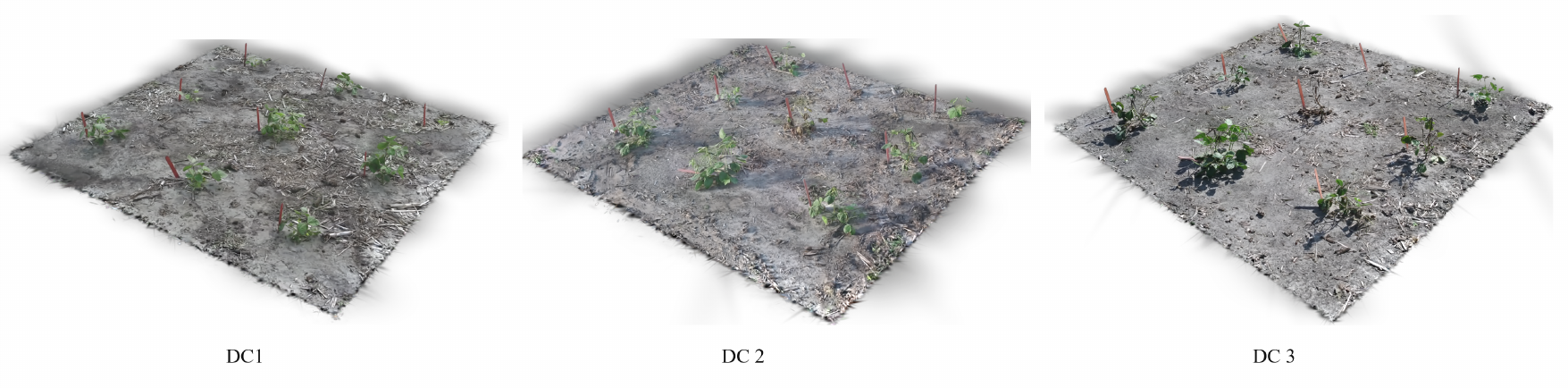}

    \caption{Temporal progression of the drone 2DGS reconstructions across DC1, DC2, and DC3. \textbf{(A)} Soybean. \textbf{(B)} Mungbean.}
    \label{fig:temporal_2dgs}
\end{figure}

\begin{figure}[t!]
    \centering
    \includegraphics[width=\textwidth,height=0.78\textheight,keepaspectratio]{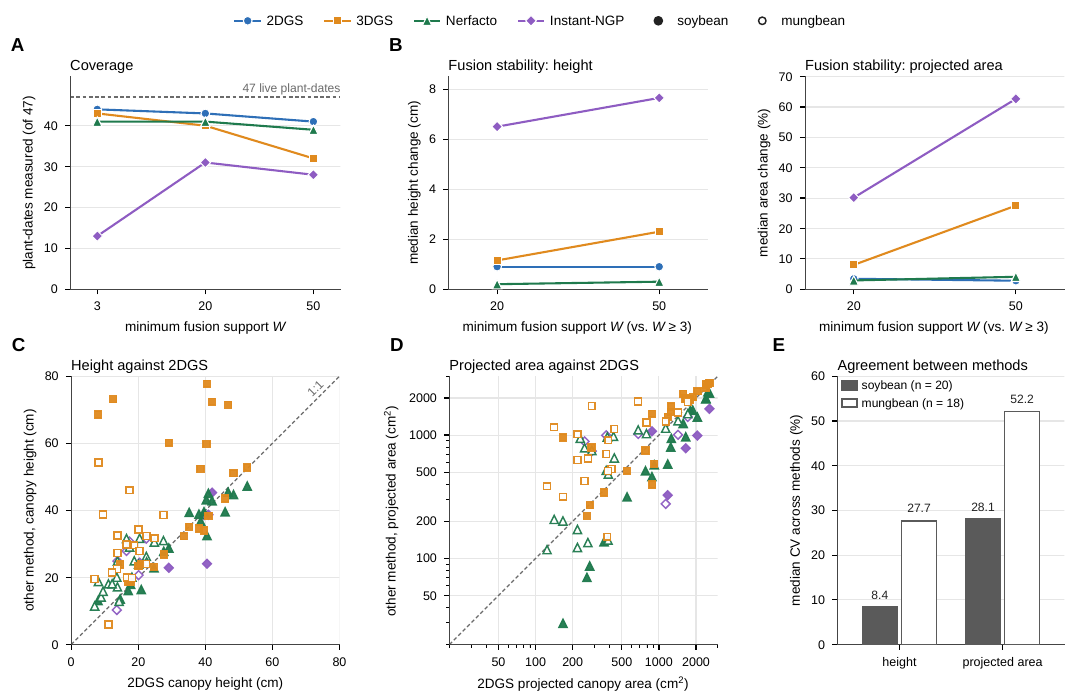}
    \caption{Canopy traits from the drone reconstructions (radius 0.30~m). \textbf{(A)} Plant-dates measured, of 47, at $W \geq 3$, 20, and 50. \textbf{(B)} Median change in height (cm) and projected canopy area (\%) at $W \geq 20$ and 50 relative to $W \geq 3$, over the plants measured at both thresholds. \textbf{(C, D)} Height and projected canopy area of 3DGS, Nerfacto, and Instant-NGP against 2DGS for the same plant-dates at $W \geq 3$, with the 1:1 line; area is shown on logarithmic axes. Filled markers, soybean; open markers, mungbean. \textbf{(E)} Median coefficient of variation across 2DGS, 3DGS, and Nerfacto per plant-date, by trait and species (20 soybean and 18 mungbean plant-dates).}
    \label{fig:drone_traits}
\end{figure}

Agreement with the handheld reference was available for only 24 plant-dates, so we next examined the coverage and stability of the canopy traits on the 47 plant-dates, using the checks described in \secref{sec:traits}. \tabref{tab:drone_traits} and \figref{fig:drone_traits} summarize these checks for the four methods on the drone. The methods differed in the geometry check, before the plant tests were applied. 2DGS, Nerfacto, and Instant-NGP recovered all 14 boards across the three dates, whereas 3DGS recovered 10 of the 14 and placed the board surfaces farther from the triangulated plane. The lowest reconstructed surface stayed within a few centimeters of the soil for 2DGS, 3DGS, and Nerfacto. Instant-NGP, in contrast, placed reconstructed material far below the soil, so the ground under the plants could not be fitted and only 13 of the 47 plant-dates passed the plant tests at $W \geq 3$; stricter fusion removed most of this material and raised the coverage of Instant-NGP. Instant-NGP is listed in \tabref{tab:drone_traits} but left out of the comparisons between methods below, because its coverage at the main setting was too low.

\begin{table}[t!]
\centering
\small
\setlength{\tabcolsep}{4pt}
\renewcommand{\arraystretch}{1.2}
\caption{Reliability of canopy height and projected canopy area from the drone reconstructions, by method, at a plant radius of 0.30~m and at $W \geq 3$ unless stated otherwise. Boards: boards recovered of 14 over the three dates, and median offset of the fused surface from the triangulated board plane. Lowest surface: maximum offset of the lowest reconstructed surface from the soil. Fusion change: median change at $W \geq 20$ / $W \geq 50$ relative to $W \geq 3$, over the plants measured at both thresholds. Rising date pairs: consecutive-date pairs in which the trait increased, of the pairs with the plant measured on both dates; the denominators differ between methods and a plant can contribute more than one pair. Means are descriptive: they are taken over the plant-dates measured by each method, which differ between methods, so they are not paired estimates of differences between methods.}
\label{tab:drone_traits}
\begin{adjustbox}{max width=\linewidth,max totalheight=0.85\textheight}
\begin{tabular}{lcccc}
\toprule
 & 2DGS & 3DGS & Nerfacto & Instant-NGP \\
\midrule
Plant-dates measured (of 47), $W \geq 3$ & 44 & 43 & 41 & 13 \\
Plant-dates measured, $W \geq 20$ / $W \geq 50$ & 43 / 41 & 40 / 32 & 41 / 39 & 31 / 28 \\
Boards recovered (of 14) & 14 & 10 & 14 & 14 \\
Board offset, median (cm) & 1.54 & 3.76 & 2.65 & 2.35 \\
Lowest surface, maximum offset (cm) & 2.37 & 5.22 & 5.32 & 37.05 \\
\midrule
Height fusion change, $W \geq 20$ / $W \geq 50$ (cm) & 0.9 / 0.9 & 1.2 / 2.3 & 0.2 / 0.3 & 6.5 / 7.6 \\
Area fusion change, $W \geq 20$ / $W \geq 50$ (\%) & 3.4 / 2.8 & 8.0 / 27.5 & 2.9 / 4.1 & 30.2 / 62.7 \\
Height rising date pairs & 25 of 27 & 22 of 26 & 22 of 23 & 3 of 4 \\
Area rising date pairs & 20 of 27 & 18 of 26 & 18 of 23 & 3 of 4 \\
\midrule
Mean height, soybean / mungbean (cm) & 31.9 / 16.1 & 44.2 / 29.4 & 32.6 / 22.6 & 33.9 / 25.1 \\
Mean area, soybean / mungbean (cm$^2$) & 1283 / 498 & 1461 / 946 & 985 / 660 & 962 / 878 \\
\bottomrule
\end{tabular}
\end{adjustbox}
\end{table}

Under stricter fusion, 2DGS and Nerfacto retained almost all plants. Among the plants that remained measurable, height estimates changed by less than 1~cm and area estimates changed by less than 5\%. This stability suggests that the 2DGS and Nerfacto surfaces were supported by multiple views, but does not establish completeness. In contrast, 3DGS lost approximately one-quarter of its plants at $W \geq 50$, and the area of the remaining plants changed by a median of 27.5\%, indicating greater sensitivity to the fusion threshold.

Across collection dates, height estimates increased between consecutive sessions in most date pairs for the three methods, consistent with plant growth but not proof of measurement accuracy. Area estimates increased less consistently, partly because the soybean canopies expanded beyond the 0.30~m radius within which projected canopy area was measured. The drone-based 2DGS reconstructions in \figref{fig:temporal_2dgs} provide a qualitative illustration of plant development in soybean and mungbean across DC1, DC2, and DC3.

The mean heights and areas in \tabref{tab:drone_traits} are taken over different sets of plants and should not be compared between methods; a fairer comparison is restricted to the plants measured by both methods. On such plants, 3DGS reported heights more than 10~cm above those of the other methods on 13 of its 43 plant-dates. On these plant-dates, the high values were associated with isolated points above the canopy, consistent with the floating geometry visible in the 3DGS reconstructions, so these height differences are relative to the other reconstructions rather than demonstrated errors. The 2DGS and Nerfacto soybean heights were similar, differing by 2.7~cm on average. On mungbean, the Nerfacto heights were a median of 5.9~cm greater than the 2DGS heights, but the more accurate of the two methods cannot be determined from these data.

The same contrast between soybean and mungbean appeared when the methods were compared on the plant-dates measured by all three (20 soybean and 18 mungbean). The variation between methods, expressed as the median CV, was moderate for soybean height (8.4\%) but much larger for mungbean height (27.7\%), and larger again for area (28.1\% for soybean and 52.2\% for mungbean). On these plants, the median 3DGS and Nerfacto areas were 1.22 and 0.82 times that of 2DGS. The 3DGS vegetation was also more fragmented, with an alpha-shape area that was a smaller fraction of its convex hull area than for 2DGS. These differences between methods were much larger than the 2 to 3\% uncertainty in area that comes from the board scale. Widening the plant radius from 0.30 to 0.45~m increased the mean 2DGS soybean area by 31\% but changed the mungbean area little, which confirms that the soybean area at the later dates was limited by the measurement radius. In summary, the drone traits from 2DGS and Nerfacto were the most complete and stable, the 3DGS traits had higher and more variable values associated with floating geometry, and the Instant-NGP traits were measured on too few plants at the main setting to be compared.

\subsection{Effect of the Platform on Traits}
\label{sec:res-crossplatform}

In the previous sections, we compared the methods within a platform. Here we compare platforms for the same method, to estimate the changes in the measured traits caused by the viewing geometry of the drone, the handheld camera, and the 360\textdegree{} robot.

\textbf{Handheld and drone.} The three main methods agreed much more closely on the handheld platform than on the drone. On the 22 handheld plant-dates measured by 2DGS, 3DGS, and Nerfacto, the median CV across the three methods was 1.3\% for height and 1.5\% for area, compared with 8.4 to 27.7\% for height and 28.1 to 52.2\% for area on the drone (\secref{sec:drone-traits}). The handheld and drone values come from different sets of plant-dates, so they describe the two platforms separately rather than the same plants. The low handheld variation shows that the traits from close-range images were repeatable across the three methods, not that the traits are correct. Instant-NGP was again the exception: most of its handheld reconstructions contained material below and around the plant and failed the attachment test, and on the few plant-dates where it was measured, it read several centimeters above the other methods. A soybean plant at DC2 was not measured by any method, because its closed canopy hid the stem base from the close-range camera.

\begin{table}[t!]
\centering
\small
\setlength{\tabcolsep}{4pt}
\renewcommand{\arraystretch}{1.2}
\caption{Agreement between platforms for the same reconstruction method: median ratio of the handheld or 360\textdegree{} value to the drone value, and of the 360\textdegree{} height to the handheld height, with the number of plant-dates in parentheses ($W \geq 3$, radius 0.30~m). Handheld to drone height is pooled over both species. 360\textdegree{} heights are uncorrected. n.a.: not available, because Instant-NGP was measured on too few handheld plants and was not measured on these plants from the 360\textdegree{} robot.}
\label{tab:cross_platform}
\fontsize{10}{12}\selectfont 
\begin{adjustbox}{max width=\linewidth,max totalheight=0.85\textheight}
\begin{tabular}{lcccccccc}
\toprule
& \multicolumn{3}{c}{Handheld / drone}
& \multicolumn{4}{c}{360\textdegree{} / drone}
& 360\textdegree{} / handheld \\
\cmidrule(lr){2-4}
\cmidrule(lr){5-8}
\cmidrule(lr){9-9}
& Height & Area, soy & Area, mung & Height, soy & Height, mung & Area, soy & Area, mung & Height \\
\midrule
2DGS        & 1.27 (22) & 1.14 (12) & 1.29 (10) & 1.31 (14) & 1.22 (16) & 1.00 (14) & 1.22 (16) & 1.03 (15) \\
3DGS        & 0.99 (22) & 1.10 (11) & 0.68 (11) & 1.14 (17) & 0.72 (15) & 0.89 (17) & 0.46 (15) & 0.99 (16) \\
Nerfacto    & 1.17 (23) & 1.70 (12) & 0.86 (11) & 0.94 (11) & 0.80 (16) & 1.02 (11) & 0.83 (16) & 0.72 (14) \\
Instant-NGP & n.a. & n.a. & n.a. & 0.85 (1) & 1.04 (1) & 0.32 (1) & 0.23 (1) & n.a. \\
\bottomrule
\end{tabular}
\end{adjustbox}
\end{table}

\begin{figure}[t!]
    \centering
    \includegraphics[width=\textwidth,height=0.78\textheight,keepaspectratio]{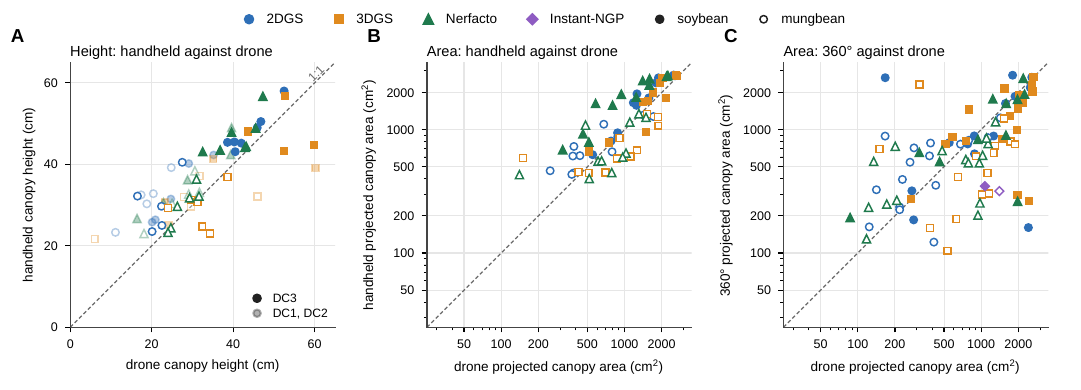}
    \caption{Agreement between platforms for the same method ($W \geq 3$, radius 0.30~m), with the 1:1 line. \textbf{(A)} Handheld against drone canopy height; DC3 plant-dates are highlighted, and DC1 and DC2 plant-dates are faded. \textbf{(B)} Handheld against drone projected canopy area. \textbf{(C)} 360\textdegree{} against drone projected canopy area. Area is shown on logarithmic axes. Filled markers, soybean; open markers, mungbean. Instant-NGP is shown only in (C), because it was measured on too few handheld plants. Sample sizes are as in \tabref{tab:cross_platform}.}
    \label{fig:cross_platform}
\end{figure}

For the same method, the handheld heights were mostly greater than the drone heights (\tabref{tab:cross_platform}, \figref{fig:cross_platform}). For 2DGS and Nerfacto, the gap was smallest at DC3 (about 9 to 12\%), when the drone measurements were most consistent, and larger at DC1, when the plants were smallest (\tabref{tab:hh_drone_by_date}). The 3DGS ratio had a wide spread but was close to one, which reflects the high drone 3DGS heights rather than closer agreement. The 2DGS ratio was largest at DC2 (1.58), because the drone 2DGS heights of the mungbean plants at that date were 17 to 25~cm, against 32 to 39~cm in the handheld reconstructions. At DC3, the largest 2DGS ratio was for mungbean plant M1, which measured 16.5~cm in the drone 2DGS reconstruction against 32.2~cm in the handheld reconstruction, whereas the drone 3DGS and Nerfacto heights of the same plant (29.8 and 31.6~cm) were close to the handheld value. Projected canopy area was generally larger in the handheld reconstructions for soybean, whereas for mungbean the ratios varied widely between methods and plants, because the drone mungbean areas were themselves unstable across methods. Most of the spread in these ratios is likely to come from the disagreement between the drone methods, because the three handheld methods agreed to within a few percent.

\textbf{360\textdegree{} robot and drone.} The 360\textdegree{} values are reported without vertical correction (\secref{sec:scaling}); the 360\textdegree{} board recovery, coverage, and growth consistency are summarized in \tabref{tab:rel360}. Projected canopy area, which depends on the horizontal scale set by the boards, agreed well between the 360\textdegree{} robot and the drone for soybean, with median ratios close to one for 2DGS, 3DGS, and Nerfacto, although individual plants scattered widely around these medians (\subfigref{fig:cross_platform}{C}). For mungbean, the agreement was weaker and depended on the method; the 3DGS area in particular was less than half the drone area. The 360\textdegree{} area also depends on the horizontal scale of each dataset, which was set by the sizes of the boards. At DC3, the two soybean boards yielded consistent scale estimates (\tabref{tab:scale}). However, after cross-platform alignment, their reconstructed positions differed from those in the drone reconstruction by approximately 13~cm. This discrepancy may reflect changes in board placement between acquisitions or a distortion of the 360\textdegree{} reconstruction between the boards and cannot be attributed to either cause from the available data. Height agreed less well and without a common direction: 2DGS read higher than the drone for both species, Nerfacto read lower for both, and 3DGS read higher for soybean and lower for mungbean. Against the handheld reference, the uncorrected 360\textdegree{} heights from 2DGS and 3DGS were close, with median ratios of 1.03 and 0.99 (\tabref{tab:cross_platform}); because the 360\textdegree{} vertical scale is not fixed by the boards, this agreement is encouraging but not independent evidence of metric height. In summary, close-range handheld imaging gave the most consistent traits across methods, the drone gave lower heights than the handheld camera for small plants, and the 360\textdegree{} robot gave soybean projected areas close to the drone but heights that need further calibration to be compared.

\section{Discussion}
\label{sec:discussion}

\subsection{Image Quality and Trait Reliability}
\label{sec:disc-method}

Rendered image quality did not consistently predict geometric agreement or trait reliability. Drone 3DGS achieved the highest mungbean image scores but recovered fewer fiducial boards, produced substantially higher height estimates for many plants, and lost approximately one-quarter of its plants under stricter fusion. In contrast, Nerfacto had the weakest drone image scores, yet its height estimates were relatively stable, and its reconstructions had the highest median geometric agreement with the handheld reference for mungbean. Photometric metrics assess the reproduction of held-out views, which in field scenes are dominated by soil and visible canopy surfaces, so these metrics do not measure the completeness of individual plant structures.

These differences are consistent with the geometric representations used by the methods. Floating Gaussians in 3DGS can introduce surfaces away from the actual canopy, contributing to fragmented vegetation and unstable trait estimates. In contrast, the surface-aligned representation and regularization used by 2DGS~\citep{Huang2DGS2024} were associated with higher plant coverage and more stable measurements. However, coverage and stability do not establish accuracy. At DC3, mungbean plant M1 had a drone 2DGS height of 16.5~cm, about half of its handheld reference height of 32.2~cm and well below the drone 3DGS and Nerfacto heights of the same plant, although it passed the plant tests (\secref{sec:traits}; \secref{sec:res-crossplatform}). Such discrepancies demonstrate the importance of independent geometric comparisons when evaluating reconstructed traits.

\subsection{Viewing Geometry and Canopy Architecture}
\label{sec:disc-platform}

The viewing geometry of the imaging platform also strongly influenced reconstruction consistency. With close-range handheld imagery, 2DGS, 3DGS, and Nerfacto produced similar height and area estimates, whereas drone reconstructions showed greater variation between methods. The drone generally underestimated height relative to the handheld reference, potentially because its more distant, oblique views resolved thin upper shoots and lower leaves less completely. A bias in the handheld board scale could also contribute: a bias of about 10\% would account for much of the DC3 height difference, and the data do not separate the two explanations. Drone 2DGS heights were lowest relative to the handheld reference at DC2; DC2 was the only session recorded in the early morning, but the data do not show that the lower sun angle was the cause.

Canopy architecture further affected geometric agreement and reconstruction consistency. Mungbean's open structure, with thin and separated leaves, was associated with lower geometric agreement and greater variation between methods than the denser soybean canopy. For the Gaussian methods, mungbean agreement improved with growth, suggesting that reconstruction reliability depends partly on the amount and distribution of visible vegetation. Capture strategies suitable for dense canopies may therefore be less effective for open canopies.

The 360\textdegree{} robot provided useful horizontal geometry: its fused surfaces agreed with the triangulated board planes, with median offsets of 1.3 to 2.2~cm (\tabref{tab:rel360}), and its soybean projected canopy areas were close to the drone estimates. However, the approximately 13~cm discrepancy in board positions at DC3 indicates remaining uncertainty in cross-platform registration (\secref{sec:res-crossplatform}). Additional fiducial targets would help distinguish board displacement from reconstruction or alignment errors. The robot's near-horizontal camera trajectory and ground-level fiducial boards also provided insufficient constraints for reliable vertical measurements. Terrain-induced motion and the nonuniform resolution of equirectangular imagery \citep{da_Silveira_2022, song_robust_2018} made reconstruction more difficult, particularly for small plants.
\subsection{Limitations}
\label{sec:limitations}

This study did not include independent manual or instrument-based measurements of plant height or area. Consequently, the results establish agreement and measurement stability rather than absolute trait accuracy. Handheld reconstructions served as close-range references, with a metric scale available for 24 of 47 plant-dates, primarily at DC3. The experiments were conducted at one site during one growing season under favorable conditions, with each method evaluated using a single configuration. The two reconstruction pipelines also estimated camera poses independently: Nerfacto and Instant-NGP used the Nerfstudio COLMAP workflow, whereas 3DGS and 2DGS used the COLMAP pipeline provided with the Gaussian Splatting implementations. Additionally, projected canopy area was restricted to a 0.30~m radius, and 360\textdegree{} height estimates remained uncorrected. The geometric comparison is based on 24 plant-dates, with two to seven per species and date, and the same plants recur across dates, so the summaries are descriptive and were not tested for significance. Conventional multi-view stereo and LiDAR were not included as baselines. These constraints limit the generalizability of the observed method rankings.

\section{Conclusions}
\label{sec:conclusion}

This study evaluated the suitability of neural 3D reconstruction methods for field-based plant phenotyping across three imaging platforms (drone, handheld smartphone, and 360\textdegree{} ground robot), four reconstruction methods (Nerfacto, Instant-NGP, 3DGS, and 2DGS), two crop species (soybean and mungbean), and three collection dates. The study examined photometric quality, geometric agreement, plant coverage, and the stability of extracted traits, and demonstrated that visually accurate reconstructions do not necessarily provide reliable measurements of plant structure. Geometric agreement and trait reliability depended on the interaction between imaging platform, reconstruction method, and canopy architecture.

Among the tested configurations, drone-based 2DGS combined high image quality with the widest plant coverage and stable traits, making it a practical candidate for field-scale visualization and geometric phenotyping. Nerfacto complemented 2DGS, achieving the highest median geometric agreement with the handheld reference for mungbean at both tolerances and the most stable heights under stricter fusion. In contrast, 3DGS achieved high photometric quality but showed floating geometry and greater sensitivity to the fusion threshold, while Instant-NGP recovered too few measurable plants at the main fusion threshold. The imaging platform also substantially influenced the measured traits. Close-range handheld reconstructions produced more consistent measurements across methods, whereas drone reconstructions showed greater variability, particularly for open mungbean canopies. The 360\textdegree{} robot demonstrated potential for horizontal canopy characterization and near-ground observations, but its uncertain vertical geometry currently limits its use for height estimation.

These findings indicate that reconstruction methods should be selected according to the intended phenotyping objective rather than photometric quality alone. Reliable evaluation requires geometric agreement, the proportion of plants measured, and trait stability to be considered alongside conventional image-quality metrics. Although the present results support the relative reliability of particular platform-method combinations, independent ground-truth measurements are required before their absolute phenotyping accuracy can be established.

Future work should prioritize validation against direct field measurements of plant height and canopy dimensions, together with evaluation across additional growing seasons, field conditions, and crop architectures. For the 360\textdegree{} platform, improved camera stabilization, stronger vertical calibration constraints, and pose-estimation methods adapted to spherical imagery could increase geometric reliability. Extending reconstruction from individual plants to larger breeding-trial plots is another important direction, particularly by integrating complementary aerial and ground-level observations. Such developments could support the extraction of additional structural traits, including canopy volume and branching characteristics, while enabling evaluation of reconstruction completeness, processing efficiency, and scalability. Ultimately, combining appropriate imaging platforms with geometrically reliable reconstruction methods will be essential for translating neural 3D representations into practical field phenotyping workflows.


\section*{Conflict of Interest Statement}
The authors declare that the research was conducted in the absence of any commercial or financial relationships that could be construed as a potential conflict of interest.

\section*{Funding}
This work was supported by the AI Institute for Resilient Agriculture (USDA-NIFA 2021-67021-35329) and Iowa State University's Plant Science Institute.

\section*{AI Statement}
During the preparation of this manuscript, the authors used ChatGPT (OpenAI), Claude (Anthropic), and Grammarly for language editing and to improve clarity and readability. The authors reviewed and edited all AI-assisted content and take full responsibility for the content of the manuscript.

\section*{Data Availability Statement}
The multi-platform image datasets, preprocessing and evaluation code, and reconstructed point clouds used in this study will be made publicly available upon acceptance.

\section*{Supplementary Material}
The Supplementary Material contains Supplementary Methods S1 to S7 (fiducial boards, vertical scale of the 360\textdegree{} reconstructions, handheld board scale, leveling for the geometric comparison, plant positions, ground fit, and choice of the alpha-shape parameter); Tables S1 to S10, giving the board scale of each drone and 360\textdegree{} dataset (\tabref{tab:scale}), the handheld captures with a metric scale (\tabref{tab:hh_inventory}), the fixed parameters of the geometry and trait extraction (\tabref{tab:trait_params}), the mean F1 over distance thresholds, the 3D agreement of the 360\textdegree{} platform, and the agreement by date (\tabref{tab:prf_supp}), the sensitivity of geometric agreement to the threshold, reference, fusion support, and plant acceptance (\tabref{tab:prf_sensitivity}), the reliability of the 360\textdegree{} traits (\tabref{tab:rel360}), the photometric quality by date (\tabref{tab:2d_by_date}), the sensitivity of projected canopy area to the area definition and plant radius (\tabref{tab:area_sensitivity}), the handheld trait reliability (\tabref{tab:hh_reliability}), and the handheld to drone height ratio by date (\tabref{tab:hh_drone_by_date}); and Figures S1 to S5, giving the F1 curves against the distance threshold (Figure~S1), the aligned point clouds of one soybean and one mungbean plant (Figures~S2 and S3), and the plot-level drone and 360\textdegree{} reconstructions for the remaining dates (Figures~S4 and S5).


\clearpage
\bibliographystyle{plainnat}
\bibliography{Refs}


\clearpage
\appendix

\begin{center}
    {\LARGE\bfseries Supplementary Material}
\end{center}
\suppressfloats[t]  
\vspace{1em}

\setcounter{figure}{0}
\setcounter{table}{0}
\setcounter{equation}{0}
\renewcommand{\thefigure}{S\arabic{figure}}
\renewcommand{\thetable}{S\arabic{table}}
\renewcommand{\theequation}{S\arabic{equation}}
\renewcommand{\theHfigure}{supp.\arabic{figure}}
\renewcommand{\theHtable}{supp.\arabic{table}}
\renewcommand{\theHequation}{supp.\arabic{equation}}

\newcommand{\figsandref}[2]{\hyperref[#1]{Figures~\ref*{#1}} and \hyperref[#2]{\ref*{#2}}}

\section*{Supplementary Methods}

\subsection*{S1. Fiducial boards}

The six square fiducial boards had a nominal side of 30.48~cm (1~ft), and each carried a unique pattern of colored cells. Every board was measured with a tape in both directions. Four were square with a side of 30.54~cm, and two were rectangular, measuring 29.5 by 30.5~cm and 30.5 by 29.5~cm. The rectangular shape of these two was first noticed in the reconstructions, whose side ratios (1.031 and 1.033) matched the ratios later measured by tape (1.031 and 1.034), and the measured dimensions were used throughout. Because several boards had lost the outer border needed for standard ArUco decoding, the boards were located with the ArUco candidate detector and identified from their full cell pattern, keeping only identifications that matched exactly one of the six boards. The checkerboards were not used for scale. The number of boards found and the spread of the scale across boards in each drone and 360\textdegree{} dataset are given in \tabref{tab:scale}.

\begin{table}[t]
\centering
\small
\setlength{\tabcolsep}{8pt}
\renewcommand{\arraystretch}{1.15}
\caption{Board scale of the drone and 360\textdegree{} datasets. Boards: number of fiducial boards recovered by triangulation. Scale CV: coefficient of variation of the scale across boards; n.a., a single board. The scale of each dataset is the median over its boards. In the drone datasets, each board was seen in 37 to 256 views, and in the 360\textdegree{} datasets in 12 to 66 views. On the 360\textdegree{} platform, the boards set the horizontal scale (Supplementary Methods S2). $^{a}$No usable board; scaled from the 0.91~m spacing of the planting grid, with an uncertainty of about 3\%.}
\label{tab:scale}
\begin{adjustbox}{max width=\linewidth,max totalheight=0.85\textheight}
\begin{tabular}{llccc}
\toprule
Platform & Species & Date & Boards & Scale CV (\%) \\
\midrule
\multirow{6}{*}{Drone}
& \multirow{3}{*}{Soybean} & DC1 & 5 & 1.04 \\
& & DC2 & 4 & 1.54 \\
& & DC3 & 5 & 1.02 \\
& \multirow{3}{*}{Mungbean} & DC1 & 3 & 0.91 \\
& & DC2 & 3 & 1.23 \\
& & DC3 & 3 & 1.51 \\
\midrule
\multirow{6}{*}{360\textdegree{}}
& \multirow{3}{*}{Soybean} & DC1 & 2 & n.a. \\
& & DC2 & 1 & n.a. \\
& & DC3 & 2 & 1.10 \\
& \multirow{3}{*}{Mungbean} & DC1 & 1 & n.a. \\
& & DC2 & 2 & 1.93 \\
& & DC3 & 0 & Grid$^{a}$ \\
\bottomrule
\end{tabular}
\end{adjustbox}
\end{table}

\subsection*{S2. Vertical scale of the 360\textdegree{} reconstructions}

The robot-mounted camera moves in a nearly horizontal plane and rotates only about the vertical axis. Under this motion, a vertical stretch of the whole scene can be absorbed by the vertical focal length (and principal point) estimated during self-calibration, so the images constrain the vertical scale only weakly, and the boards, which lie flat on the soil, set only the horizontal scale. Consistent with this, two independent pose solutions of the same 360\textdegree{} frames placed the camera at heights above the soil that differed by factors of 0.82 to 1.16. These factors were predicted to within 0.02 by the estimated ratio of vertical to horizontal focal length and the camera pitch, and that ratio ranged from 0.83 to 1.73 across datasets in the board-scaled pose solutions. For this reason, 360\textdegree{} heights are reported as uncorrected values in the main text.

\subsection*{S3. Handheld board scale}

Boards were usually visible in only a short run of consecutive handheld images, whose range of viewing angles was too narrow for reliable triangulation, so scale was computed from single images. In each image, the pose of the board in centimeters was obtained by perspective-n-point estimation from its four corners and its measured size. The sparse SfM points that project onto the board and onto the soil immediately around it, corrected for the 1.0~cm board thickness, give the same surface in reconstruction units. The ratio of the two distances along each viewing ray, combined by a trimmed median over points and then over images, gives the scale of the capture. An image was used only if the board reprojected to within 8 pixels, at least 30 sparse points, five of them on the board, supported the estimate, and the median absolute deviation of the per-point ratios was at most 4\%.

On the seven captures in which a board was seen from enough views to triangulate, this single-image scale agreed with triangulation to within 2.3\% in six. In the seventh, the two differed by 12\%; two boards on opposite sides of the plant supported the single-image value, which was kept with the difference quoted as its uncertainty. In the accepted captures where two or more boards were visible, their scales agreed to within 1 to 4\%. A capture was accepted when two boards agreed to within 5\% or one board passed in at least three images, or, with lower confidence, when one board passed in one or two images. As a check that does not use the boards, the radius of the camera path implied by the scale had to be at least 35~cm, consistent with the 0.5 to 1~m capture distance. The handheld scale was not obtained by registering the handheld reconstruction to the drone reconstruction, because registration on flat soil constrains scale poorly and would pull the handheld traits toward the drone values they are compared with.

Of the 49 handheld captures, 33 contained at least one verified board, and 29 had at least one image that passed the acceptance rules; one of these was a capture of the senescent plant M5. Of the remaining 28, two were excluded by the camera-path check (S5 and M9 at DC2), and one, whose two boards disagreed by 18\% (S1 at DC1), was flagged and not used. In one more (S8 at DC2), the closed canopy hid the base of the stem from the close-range camera, and no method passed the plant tests. The other 24 captures are the metric handheld plant-dates used in the main text (\tabref{tab:hh_inventory}).

\begin{table}[t!]
\centering
\small
\setlength{\tabcolsep}{5pt}
\renewcommand{\arraystretch}{1.2}
\caption{Handheld captures with a metric board scale, by date and species. Scaled: live plants whose capture had at least one image that passed the acceptance rules (Supplementary Methods S3). Used: the metric handheld plant-dates of the main text, with the acceptance level in parentheses (A: two boards agreeing to within 5\% or one board in at least three images; B: one board in one or two images, or, for M3 at DC1, a single-image scale that differed from triangulation by 12\%). At S3 at DC2 there was no handheld Gaussian model, and handheld Nerfacto served as the reference.}
\label{tab:hh_inventory}
\begin{adjustbox}{max width=\linewidth,max totalheight=0.85\textheight}
\begin{tabular}{llcc>{\raggedright\arraybackslash}p{5.2cm}>{\raggedright\arraybackslash}p{4.0cm}}
\toprule
Date & Species & Live plants & Scaled & Used (level) & Scaled but not used \\
\midrule
\multirow{2}{*}{DC1} & Soybean & 8 & 4 & S2 (A), S3 (B), S7 (A) & S1 (boards disagreed by 18\%) \\
 & Mungbean & 9 & 2 & M3 (B), M6 (B) & \\
\midrule
\multirow{2}{*}{DC2} & Soybean & 8 & 5 & S3 (B), S4 (A), S6 (B) & S5 (camera path); S8 (no plant passed the plant tests) \\
 & Mungbean & 7 & 4 & M2 (A), M3 (A), M6 (B) & M9 (camera path) \\
\midrule
\multirow{2}{*}{DC3} & Soybean & 8 & 7 & S1 (B), S2 (A), S3 (A), S4 (A), S6 (A), S7 (B), S8 (A) & \\
 & Mungbean & 7 & 6 & M1 (B), M2 (A), M3 (A), M6 (A), M7 (A), M9 (A) & \\
\midrule
Total & & 47 & 28 & 24 (13 soybean, 11 mungbean) & 4 \\
\bottomrule
\end{tabular}
\end{adjustbox}
\end{table}

\subsection*{S4. Leveling for the geometric comparison}

\begin{figure}[t!]
\centering
\includegraphics[width=\textwidth,height=0.78\textheight,keepaspectratio]{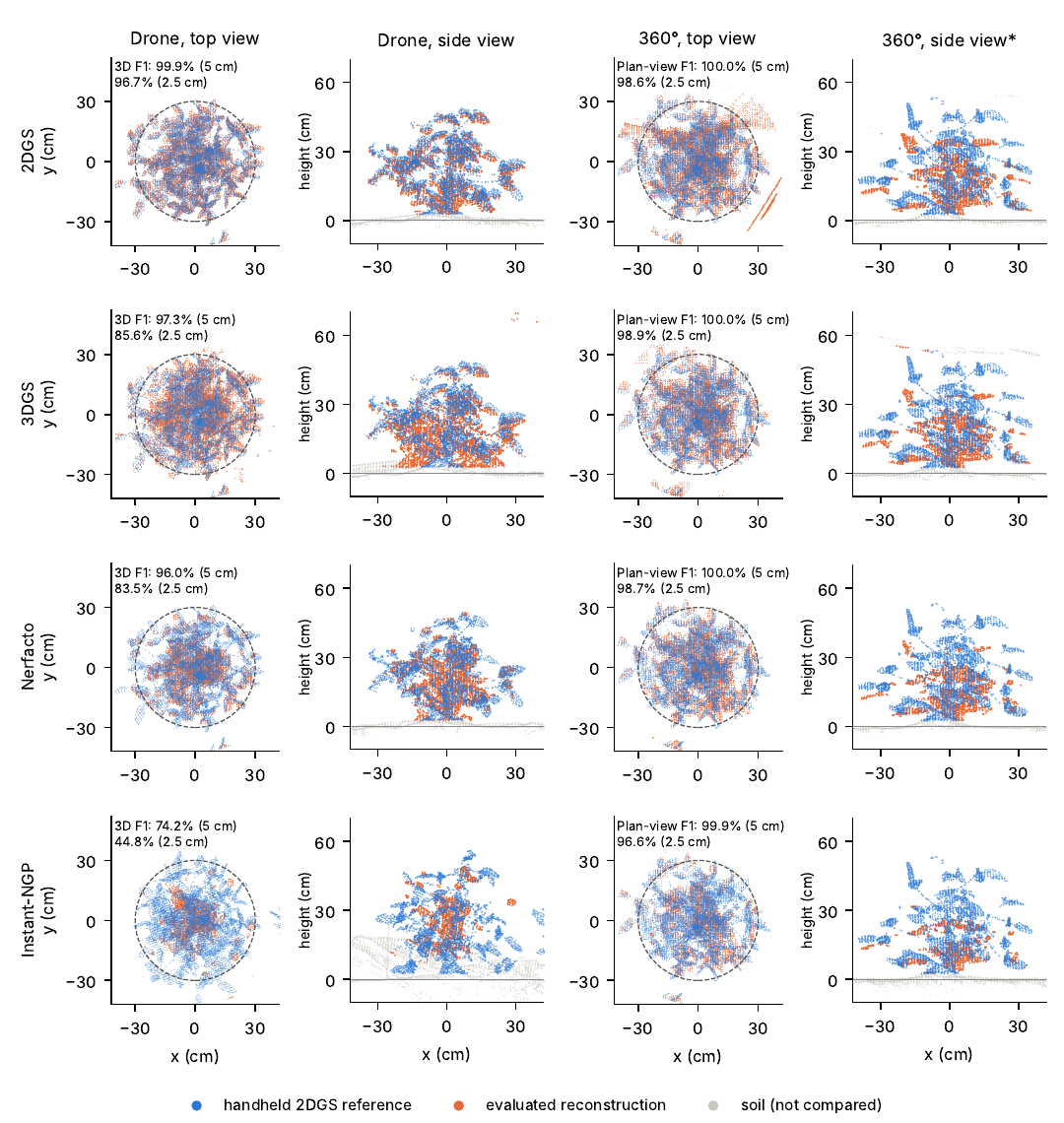}
\caption{Geometric agreement for one soybean plant (S2, DC3) after rigid alignment: the handheld 2DGS reference (blue) and the evaluated drone and 360\textdegree{} reconstructions (orange) of each method (rows). Top views show the vegetation points within 0.42~m of the plant, with the 0.30~m measurement disc dashed; side views show a slice $|y| < 6$~cm, with heights above each cloud's own soil plane and the soil in gray (not compared). Drone panels give the 3D F1 and 360\textdegree{} panels the plan-view F1, at 5~cm and 2.5~cm, as in Table~3 of the main text. $^{*}$The 360\textdegree{} side views use the uncorrected, weakly constrained vertical scale (Supplementary Methods S2).}
\label{fig:overlay_soy}
\end{figure}

Before the heading sweep and ICP refinement described in the main text, each cloud (evaluated and reference) was leveled on its own soil. A robust plane through the soil within 0.65~m of the plant, the same rule as for the trait ground (Supplementary Methods S6), fixed height, roll, and pitch, and the origin was placed on the soil below the vegetation centroid. Examples of the aligned clouds are shown in \figsandref{fig:overlay_soy}{fig:overlay_mung}.

\subsection*{S5. Plant positions}

Drone traits were extracted from the reconstructions of both the soybean and the mungbean flights. In each plot, plant positions come from the $3 \times 3$ planting grid with 0.91~m spacing. The soybean grid was positioned using the ground control target placed in its empty center cell. The mungbean plot had no such target, so its grid was first positioned from the known gap between the two plots and then shifted by at most half a plant spacing to best match the vegetation. The grid was fitted once per drone reconstruction on the 2DGS cloud and used unchanged for every drone method and fusion-support threshold, so that all methods are measured at the same plant positions.

For the 360\textdegree{} reconstructions, the drone grid of the same date was transferred through the targets visible in both, exactly where two targets were shared and by a constrained rotation search where one or none was. The transfer was computed once per 360\textdegree{} dataset and used for every method and fusion-support threshold. Applied to the drone clouds themselves, this transfer reproduced the drone heights to within 0.5~cm, and with the targets withheld it recovered the grid rotation to within 1 to 5\textdegree{} and its scale to within 3\%.

Each handheld reconstruction contains a single plant, which was located at the vegetation centroid nearest the center of the camera path and refined within 0.30~m. Plant identities were kept consistent across dates using the center target and the two species plots as fixed references.

\subsection*{S6. Ground fit}

The ground was fitted separately for each plant, because a single plane per plot did not follow the soil across the mungbean plot, which rises by about 10~cm toward one corner. The soil within 0.65~m of the plant position was divided into 20~cm cells, the densest 1~cm layer in the lower half of each cell was taken as the soil surface, and a robust plane was fitted to these cell estimates with a trimming band from 4~cm below to 2~cm above the plane. All heights are measured perpendicular to this plane.

\subsection*{S7. Choice of the alpha-shape parameter}

The alpha-shape parameter was set to $\alpha = 5$~cm after comparing 3, 5, and 8~cm on one dataset (drone 2DGS, DC3, $W \geq 3$, radius 0.30~m). For soybean plant S2, the projected area was 1698, 1883, and 1912~cm$^2$ at $\alpha$ = 3, 5, and 8~cm, against a convex hull area of 1959~cm$^2$, and for mungbean plant M2 it was 1596, 1715, and 1918~cm$^2$, against 2077~cm$^2$. At 3~cm, holes opened inside continuous soybean foliage, and at 8~cm, the shape bridged the gaps between mungbean leaves.

\FloatBarrier
\clearpage
\section*{Supplementary Tables}

\begin{table}[h!]
\centering
\small
\setlength{\tabcolsep}{5pt}
\renewcommand{\arraystretch}{1.2}
\caption{Fixed parameters of the geometry extraction and trait extraction, applied in the same way to every platform, method, species, and date. Values in parentheses are sensitivity settings.}
\label{tab:trait_params}
\begin{adjustbox}{max width=\linewidth,max totalheight=0.85\textheight}
\begin{tabular}{>{\raggedright\arraybackslash}p{3.2cm}>{\raggedright\arraybackslash}p{5.6cm}>{\raggedright\arraybackslash}p{5.2cm}}
\toprule
\textbf{Stage} & \textbf{Parameter} & \textbf{Value} \\
\midrule
\multirow{4}{*}{Depth fusion}
& Depth rendered & Expected depth at every training camera \\
& TSDF voxel size / truncation & 0.5~cm / 2.5~cm \\
& Minimum fusion support $W$ (views per surface voxel) & 3 (20, 50) \\
& Output grid & 1.25~cm \\
\midrule
\multirow{3}{*}{Ground}
& Soil region & Within 0.65~m of the plant position \\
& Soil cell size & 20~cm \\
& Robust plane trimming band & $-4$ to $+2$~cm \\
\midrule
\multirow{4}{*}{Vegetation}
& Height above ground & $>$ 3~cm \\
& Excess-green index & $>$ 0.03 \\
& Stake-colored points & Excluded \\
& Plant radius & 0.30~m (0.45~m) \\
\midrule
\multirow{3}{*}{Plant acceptance}
& Vegetation voxels & $\geq$ 60 \\
& Centroid offset from plant position & $\leq$ 0.25~m \\
& Lowest decile of vegetation height & $\leq$ 10~cm above ground \\
\midrule
\multirow{2}{*}{Traits}
& Canopy height & 99th percentile of vegetation height \\
& Projected canopy area & 2D alpha shape, $\alpha = 5$~cm (convex hull) \\
\midrule
\multirow{4}{3.2cm}{Geometric agreement}
& Reference & Handheld 2DGS (handheld Nerfacto) \\
& Points compared & Vegetation as above, $W \geq 3$, 1.25~cm grid \\
& Alignment & Soil leveling, 5\textdegree{} heading sweep, ICP on $x$, $y$, yaw (6~cm) \\
& Distance threshold $\tau$ & 5~cm (2.5~cm, 1.25~cm) \\
\bottomrule
\end{tabular}
\end{adjustbox}
\end{table}

\begin{table}[t!]
\centering
\small
\setlength{\tabcolsep}{5pt}
\renewcommand{\arraystretch}{1.2}
\caption{Threshold-free geometric agreement with the handheld reference: median over plant-dates of the mean F1 (\%) over distance thresholds from 0.5 to 10~cm (normalized area under the F1 curve), listed as 2DGS / 3DGS / Nerfacto / Instant-NGP (top). The last two rows of the top part give the 3D agreement of the 360\textdegree{} platform as median F1 at 5~cm and at 2.5~cm. The 360\textdegree{} 3D values depend on the uncorrected, weakly constrained vertical scale (Supplementary Methods S2). Soybean $n = 13$, mungbean $n = 11$ plant-dates. Bottom: median 3D F1 (\%) at $\tau = 5$~cm by collection date, with the number of plant-dates per date in the first row; with only two to seven plant-dates per date and species, differences between dates are indicative only.}
\label{tab:prf_supp}
\begin{adjustbox}{max width=\linewidth}
\begin{tabular}{lll}
\toprule
 & Soybean & Mungbean \\
\midrule
Drone, 3D (mean F1) & 82.5 / 83.7 / 81.5 / 51.2 & 61.4 / 74.1 / 78.3 / 57.7 \\
Drone, plan view (mean F1) & 97.5 / 97.6 / 92.3 / 84.4 & 93.6 / 89.1 / 88.4 / 74.7 \\
360\textdegree{}, plan view (mean F1) & 96.9 / 96.2 / 95.2 / 90.5 & 89.0 / 86.6 / 85.1 / 64.3 \\
360\textdegree{}, 3D (mean F1) & 72.8 / 75.2 / 74.1 / 66.4 & 60.0 / 56.2 / 51.9 / 23.7 \\
\midrule
360\textdegree{}, 3D, F1 at 5~cm & 82.9 / 86.0 / 84.0 / 77.1 & 64.6 / 61.1 / 56.9 / 20.7 \\
360\textdegree{}, 3D, F1 at 2.5~cm & 57.1 / 59.8 / 56.2 / 43.4 & 36.2 / 31.2 / 38.5 / 9.9 \\
\bottomrule
\end{tabular}
\end{adjustbox}

\begin{adjustbox}{max width=\linewidth}
\begin{tabular}{llcccccc}
\toprule
& & \multicolumn{3}{c}{Soybean} & \multicolumn{3}{c}{Mungbean} \\
\cmidrule(lr){3-5}\cmidrule(lr){6-8}
& & DC1 & DC2 & DC3 & DC1 & DC2 & DC3 \\
\midrule
\multicolumn{2}{l}{Plant-dates ($n$)} & 3 & 3 & 7 & 2 & 3 & 6 \\
\midrule
\multirow{4}{*}{Drone, 3D}
& 2DGS        & 96.8 & 76.5 & 99.3 & 68.2 & 65.2 & 84.3 \\
& 3DGS        & 97.1 & 79.1 & 97.3 & 73.0 & 81.6 & 88.6 \\
& Nerfacto    & 87.2 & 91.6 & 95.9 & 88.7 & 77.1 & 86.5 \\
& Instant-NGP & 0.0  & 47.9 & 74.2 & 0.0  & 72.7 & 67.8 \\
\midrule
\multirow{4}{*}{360\textdegree{}, 3D}
& 2DGS        & 99.5 & 58.2 & 82.9 & 98.1 & 68.0 & 63.2 \\
& 3DGS        & 98.7 & 67.8 & 86.0 & 97.3 & 63.5 & 32.0 \\
& Nerfacto    & 97.2 & 72.6 & 84.0 & 97.6 & 67.3 & 46.2 \\
& Instant-NGP & 0.0  & 69.6 & 79.2 & 17.1 & 51.4 & 20.0 \\
\bottomrule
\end{tabular}
\end{adjustbox}
\end{table}

\begin{table}[t!]
\centering
\small
\setlength{\tabcolsep}{6pt}
\renewcommand{\arraystretch}{1.2}
\caption{Sensitivity of the drone 3D geometric agreement: median F1 (\%) over the plant-dates of both species. Main setting: handheld 2DGS reference, $W \geq 3$ clouds, $\tau = 5$~cm, all 24 plant-dates (a plant-date with no reconstructed vegetation counts as F1 = 0). Each other row changes one setting. For the trait-accepted row, only plant-dates at which the evaluated drone reconstruction passed the plant tests are included, with $n$ in parentheses.}
\label{tab:prf_sensitivity}
\begin{adjustbox}{max width=\linewidth,max totalheight=0.85\textheight}
\begin{tabular}{lcccc}
\toprule
Setting & 2DGS & 3DGS & Nerfacto & Instant-NGP \\
\midrule
Main ($\tau = 5$~cm) & 91.2 & 90.2 & 88.4 & 53.9 \\
Strict threshold ($\tau = 2.5$~cm) & 58.0 & 64.1 & 69.0 & 28.8 \\
Stricter threshold ($\tau = 1.25$~cm) & 28.1 & 31.4 & 40.6 & 12.4 \\
Handheld Nerfacto reference ($\tau = 5$~cm) & 89.8 & 92.1 & 90.8 & 53.0 \\
$W \geq 50$ clouds ($\tau = 5$~cm; $n$ = 14 to 15) & 70.9 & 67.6 & 75.2 & 44.1 \\
Trait-accepted plant-dates only ($\tau = 5$~cm) & 89.3 (23) & 90.2 (24) & 87.7 (23) & 77.1 (10) \\
\bottomrule
\end{tabular}
\end{adjustbox}
\end{table}

\begin{table}[t!]
\centering
\small
\setlength{\tabcolsep}{5pt}
\renewcommand{\arraystretch}{1.1}
\caption{Photometric quality on held-out views by collection date. Table~2 of the main text gives the mean over the three dates.}
\label{tab:2d_by_date}
\begin{adjustbox}{max width=\linewidth,max totalheight=0.85\textheight}
\begin{tabular}{llcccccc}
\toprule
\multirow{2}{*}{Method} & \multirow{2}{*}{Platform}
& \multicolumn{3}{c}{Soybean} & \multicolumn{3}{c}{Mungbean} \\
\cmidrule(lr){3-5}\cmidrule(lr){6-8}
& & DC1 & DC2 & DC3 & DC1 & DC2 & DC3 \\
\midrule
\multicolumn{8}{l}{\textbf{PSNR (dB) $\uparrow$}} \\
\midrule
Nerfacto & Drone & 18.0 & 18.1 & 17.9 & 21.5 & 20.2 & 20.1 \\
 & 360\textdegree{} & 18.8 & 18.3 & 17.7 & 18.6 & 22.1 & 15.7 \\
 & Handheld & 18.6 & 21.0 & 21.7 & 17.6 & 20.8 & 19.7 \\
\addlinespace[2pt]
Instant-NGP & Drone & 20.7 & 18.1 & 22.0 & 24.2 & 24.1 & 22.9 \\
 & 360\textdegree{} & 18.8 & 19.4 & 20.9 & 18.6 & 24.1 & 18.1 \\
 & Handheld & 21.1 & 22.9 & 23.6 & 19.8 & 23.8 & 22.9 \\
\addlinespace[2pt]
3DGS & Drone & 15.1 & 29.6 & 27.9 & 32.1 & 32.3 & 29.0 \\
 & 360\textdegree{} & 26.2 & 22.7 & 24.2 & 26.7 & 28.6 & 21.0 \\
 & Handheld & 21.2 & 24.2 & 25.3 & 21.4 & 25.4 & 20.8 \\
\addlinespace[2pt]
2DGS & Drone & 29.0 & 27.6 & 26.1 & 30.7 & 30.1 & 27.1 \\
 & 360\textdegree{} & 25.2 & 22.5 & 23.2 & 25.8 & 27.3 & 20.5 \\
 & Handheld & 21.4 & 24.1 & 25.3 & 21.4 & 25.2 & 20.9 \\
\midrule
\multicolumn{8}{l}{\textbf{SSIM $\uparrow$}} \\
\midrule
Nerfacto & Drone & 0.141 & 0.137 & 0.145 & 0.311 & 0.191 & 0.320 \\
 & 360\textdegree{} & 0.285 & 0.521 & 0.362 & 0.307 & 0.410 & 0.238 \\
 & Handheld & 0.357 & 0.486 & 0.509 & 0.418 & 0.500 & 0.456 \\
\addlinespace[2pt]
Instant-NGP & Drone & 0.518 & 0.126 & 0.488 & 0.533 & 0.545 & 0.543 \\
 & 360\textdegree{} & 0.284 & 0.547 & 0.585 & 0.305 & 0.545 & 0.437 \\
 & Handheld & 0.634 & 0.638 & 0.649 & 0.618 & 0.722 & 0.692 \\
\addlinespace[2pt]
3DGS & Drone & 0.148 & 0.934 & 0.916 & 0.925 & 0.937 & 0.923 \\
 & 360\textdegree{} & 0.812 & 0.613 & 0.807 & 0.848 & 0.858 & 0.688 \\
 & Handheld & 0.702 & 0.754 & 0.768 & 0.729 & 0.795 & 0.705 \\
\addlinespace[2pt]
2DGS & Drone & 0.886 & 0.903 & 0.882 & 0.904 & 0.905 & 0.891 \\
 & 360\textdegree{} & 0.776 & 0.606 & 0.777 & 0.818 & 0.821 & 0.661 \\
 & Handheld & 0.727 & 0.757 & 0.770 & 0.737 & 0.796 & 0.721 \\
\midrule
\multicolumn{8}{l}{\textbf{LPIPS $\downarrow$}} \\
\midrule
Nerfacto & Drone & 0.587 & 0.621 & 0.552 & 0.568 & 0.662 & 0.469 \\
 & 360\textdegree{} & 0.333 & 0.421 & 0.327 & 0.302 & 0.360 & 0.401 \\
 & Handheld & 0.272 & 0.247 & 0.232 & 0.302 & 0.200 & 0.210 \\
\addlinespace[2pt]
Instant-NGP & Drone & 0.456 & 0.556 & 0.463 & 0.486 & 0.371 & 0.412 \\
 & 360\textdegree{} & 0.330 & 0.448 & 0.321 & 0.292 & 0.371 & 0.391 \\
 & Handheld & 0.295 & 0.281 & 0.271 & 0.315 & 0.216 & 0.223 \\
\addlinespace[2pt]
3DGS & Drone & 0.552 & 0.089 & 0.094 & 0.094 & 0.095 & 0.090 \\
 & 360\textdegree{} & 0.217 & 0.361 & 0.246 & 0.176 & 0.177 & 0.288 \\
 & Handheld & 0.268 & 0.268 & 0.249 & 0.278 & 0.238 & 0.268 \\
\addlinespace[2pt]
2DGS & Drone & 0.138 & 0.129 & 0.136 & 0.121 & 0.138 & 0.131 \\
 & 360\textdegree{} & 0.268 & 0.393 & 0.286 & 0.215 & 0.228 & 0.326 \\
 & Handheld & 0.272 & 0.280 & 0.260 & 0.281 & 0.249 & 0.266 \\
\bottomrule
\end{tabular}
\end{adjustbox}
\end{table}

\begin{table}[t!]
\centering
\small
\setlength{\tabcolsep}{6pt}
\renewcommand{\arraystretch}{1.2}
\caption{Sensitivity of the drone projected canopy area to the area definition and the plant radius ($W \geq 3$). Top: median ratio of the alpha-shape area ($\alpha = 5$~cm) to the convex hull area of the same vegetation, radius 0.30~m; a lower ratio means more scattered, fragmented vegetation. Bottom: effect of widening the plant radius from 0.30 to 0.45~m. Height and plant acceptance always use the 0.30~m points.}
\label{tab:area_sensitivity}
\begin{adjustbox}{max width=\linewidth}
\begin{tabular}{lcccc}
\toprule
 & 2DGS & 3DGS & Nerfacto & Instant-NGP \\
\midrule
Alpha-shape / convex hull area, median & 0.85 & 0.66 & 0.75 & 0.72 \\
\bottomrule
\end{tabular}
\end{adjustbox}

\vspace{1em}

\begin{adjustbox}{max width=\linewidth}
\begin{tabular}{lcc}
\toprule
 & $r = 0.30$~m & $r = 0.45$~m \\
\midrule
2DGS mean projected area, soybean (cm$^2$) & 1283 & 1675 \\
2DGS mean projected area, mungbean (cm$^2$) & 498 & 529 \\
Median CV of area across 2DGS, 3DGS, and Nerfacto, both species (\%) & 33.9 & 50.6 \\
\bottomrule
\end{tabular}
\end{adjustbox}
\end{table}

\begin{table}[t!]
\centering
\small
\setlength{\tabcolsep}{6pt}
\renewcommand{\arraystretch}{1.2}
\caption{Handheld trait reliability on the 24 metric handheld plant-dates ($W \geq 3$, radius 0.30~m). The CV across methods is computed over the 22 plant-dates measured by all of 2DGS, 3DGS, and Nerfacto. Instant-NGP is not included in the CV because it was measured on too few plant-dates. The ratios of the handheld to the drone values are given in Table~5 of the main text.}
\label{tab:hh_reliability}
\begin{adjustbox}{max width=\linewidth}
\begin{tabular}{lcccc}
\toprule
 & 2DGS & 3DGS & Nerfacto & Instant-NGP \\
\midrule
Plant-dates measured (of 24) & 23 & 22 & 24 & 5 \\
Not measured: no model & 1 & 2 & 0 & 0 \\
Not measured: attachment test failed & 0 & 0 & 0 & 19 \\
\bottomrule
\end{tabular}
\end{adjustbox}

\vspace{1em}

\begin{adjustbox}{max width=\linewidth}
\begin{tabular}{lcc}
\toprule
CV across 2DGS, 3DGS, and Nerfacto ($n = 22$) & Median (\%) & Maximum (\%) \\
\midrule
Canopy height & 1.3 & 4.8 \\
Projected canopy area, both species & 1.5 & 16.5 \\
Projected canopy area, soybean / mungbean & 1.1 / 2.1 & \\
\bottomrule
\end{tabular}
\end{adjustbox}
\end{table}

\begin{table}[t!]
\centering
\small
\setlength{\tabcolsep}{8pt}
\renewcommand{\arraystretch}{1.2}
\caption{Ratio of the handheld to the drone canopy height for the same method, by collection date: median over plant-dates, both species pooled, with the number of plant-dates in parentheses ($W \geq 3$, radius 0.30~m). Table~5 of the main text gives the values over all dates. The DC2 2DGS ratio reflects low drone 2DGS heights of the mungbean plants at that date.}
\label{tab:hh_drone_by_date}
\begin{adjustbox}{max width=\linewidth,max totalheight=0.85\textheight}
\begin{tabular}{lccc}
\toprule
 & DC1 & DC2 & DC3 \\
\midrule
2DGS     & 1.28 (5) & 1.58 (5) & 1.12 (12) \\
3DGS     & 1.18 (4) & 1.15 (5) & 0.82 (13) \\
Nerfacto & 1.30 (4) & 1.18 (6) & 1.09 (13) \\
\bottomrule
\end{tabular}
\end{adjustbox}
\end{table}

\FloatBarrier

\begin{table}[t!]
\centering
\small
\setlength{\tabcolsep}{6pt}
\renewcommand{\arraystretch}{1.2}
\caption{Reliability of the 360\textdegree{} traits by method (radius 0.30~m). Heights are uncorrected values (Supplementary Methods S2). Boards: boards recovered over the five 360\textdegree{} datasets with a board, and median offset of the fused surface from the triangulated board plane. Rising date pairs: consecutive-date pairs in which height increased, of the pairs with the plant measured on both dates ($W \geq 3$). Height difference: median signed difference between the 360\textdegree{} and drone heights from the same method, with the number of plant-dates in parentheses.}
\label{tab:rel360}
\begin{adjustbox}{max width=\linewidth,max totalheight=0.85\textheight}
\begin{tabular}{lcccc}
\toprule
 & 2DGS & 3DGS & Nerfacto & Instant-NGP \\
\midrule
Boards recovered (of 8) & 8 & 8 & 8 & 8 \\
Board offset, median (cm) & 1.34 & 1.42 & 1.81 & 2.17 \\
Plant-dates measured (of 47), $W \geq 3$ & 31 & 35 & 28 & 6 \\
Plant-dates measured, $W \geq 20$ / $W \geq 50$ & 31 / 31 & 33 / 30 & 30 / 26 & 26 / 22 \\
Height rising date pairs & 5 of 11 & 9 of 16 & 5 of 10 & 0 of 0 \\
360\textdegree{} minus drone height, median (cm) & $+6.5$ (30) & $-4.1$ (32) & $-2.4$ (27) & $-1.2$ (2) \\
\bottomrule
\end{tabular}
\end{adjustbox}

\vspace{0.6em}
\begin{minipage}{0.9\textwidth}\small
The 360\textdegree{} heights include single large departures from the other platforms. For example, the 360\textdegree{} 3DGS height of mungbean plant M4 at DC3 was 89.4~cm, against 12.2 to 21.5~cm from the drone 2DGS, 3DGS, and Nerfacto reconstructions, because of floating geometry above the plant.
\end{minipage}
\end{table}


\section*{Supplementary Figures}

\begin{figure}[h!]
\centering
\includegraphics[width=\textwidth,height=0.78\textheight,keepaspectratio]{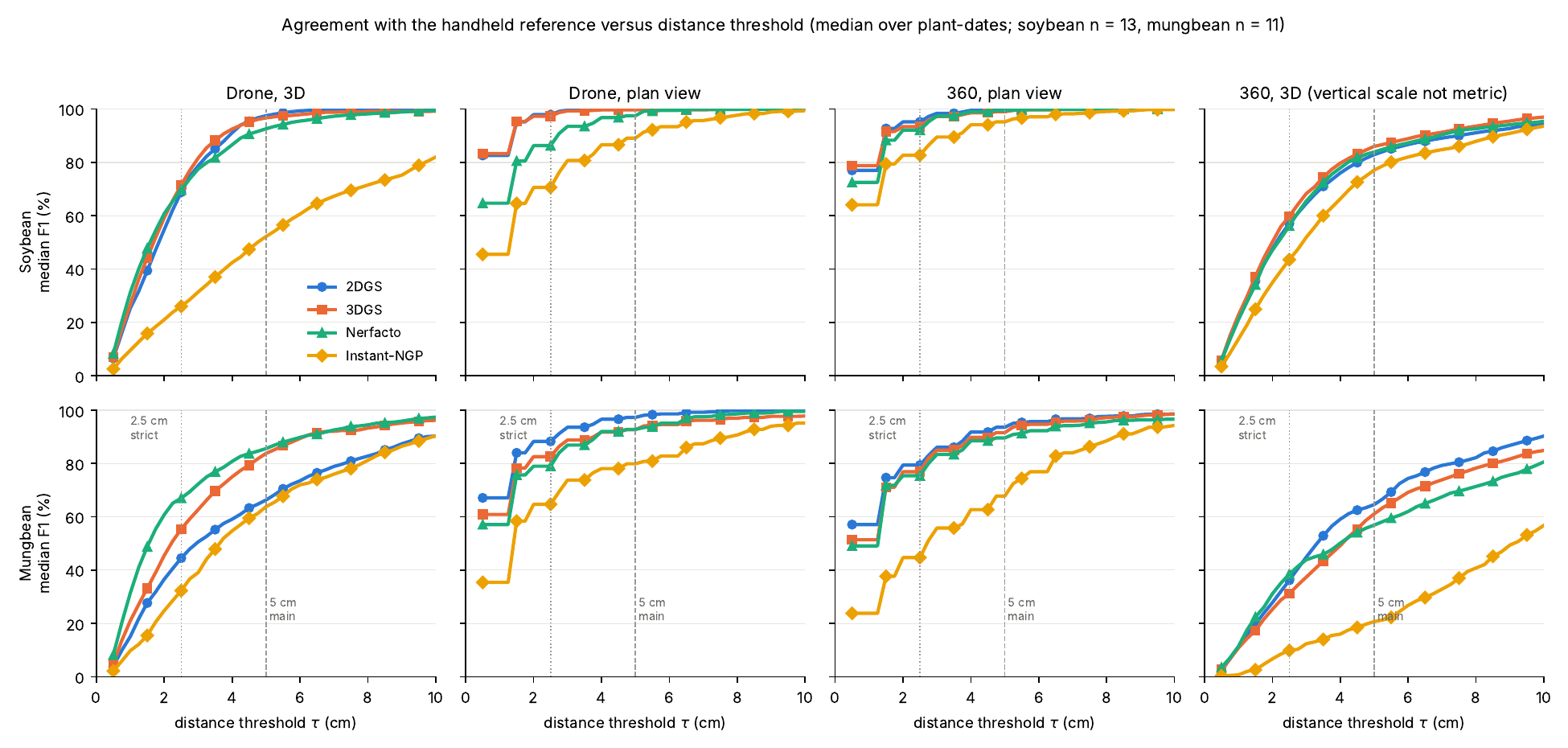}
\caption{Median F1 against the distance threshold $\tau$ (0.5 to 10~cm) for drone 3D, drone plan view, 360\textdegree{} plan view, and 360\textdegree{} 3D (columns), for soybean ($n = 13$ plant-dates, top) and mungbean ($n = 11$, bottom), with the handheld reconstructions as the reference. The dotted line marks the strict threshold of 2.5~cm and the dashed line the primary threshold of 5~cm. The 360\textdegree{} 3D values depend on the uncorrected, weakly constrained vertical scale (Supplementary Methods S2). Plan-view curves are stepped because the points lie on a 1.25~cm grid.}
\label{fig:prf_curves}
\end{figure}

\begin{figure}[t!]
\centering
\includegraphics[width=\textwidth,height=0.78\textheight,keepaspectratio]{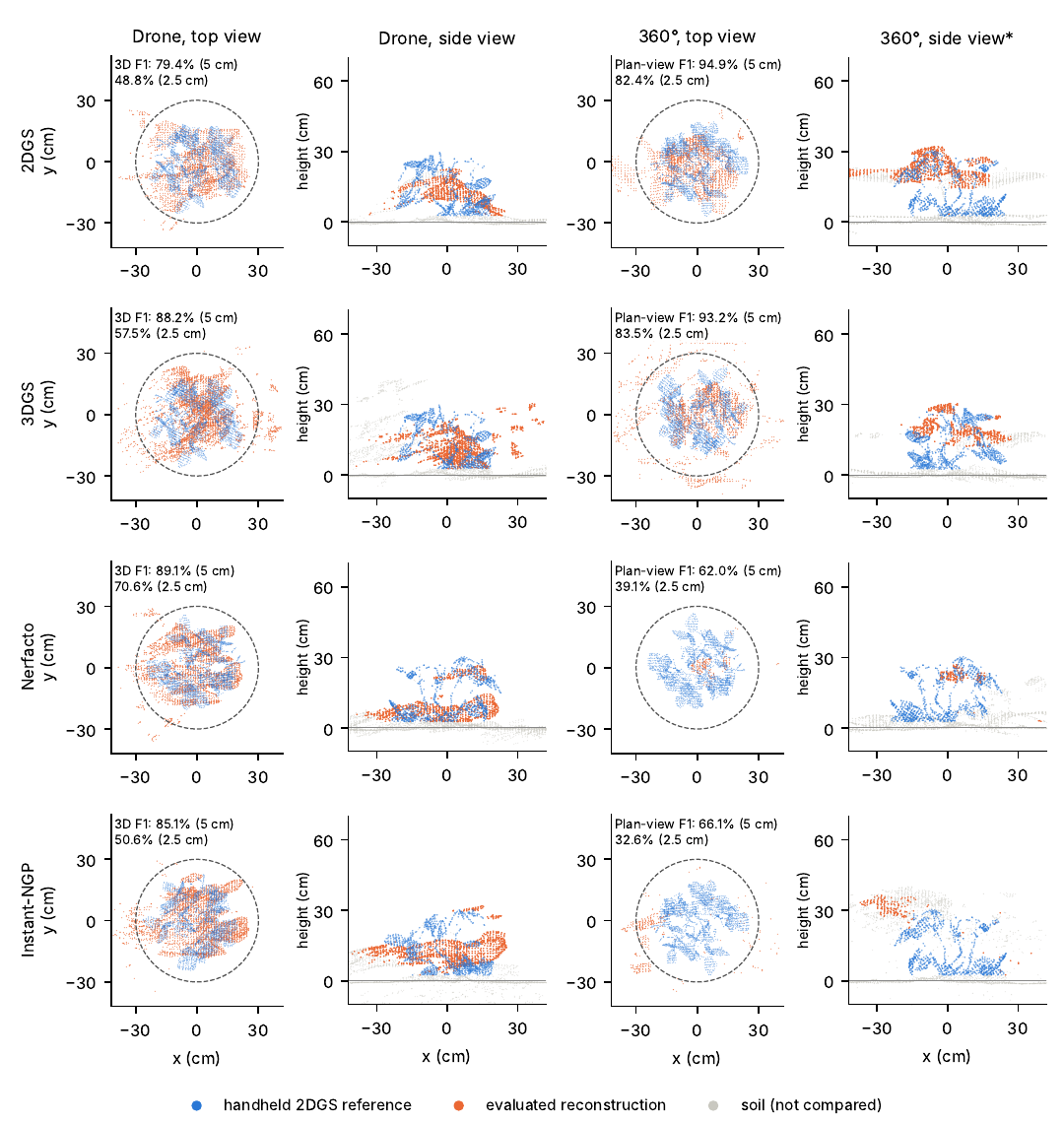}
\caption{Geometric agreement for one mungbean plant (M2, DC3) after rigid alignment, shown as in \figref{fig:overlay_soy}, with the handheld 2DGS reference in blue and the evaluated drone and 360\textdegree{} reconstructions of each method (rows) in orange. Drone panels give the 3D F1 and 360\textdegree{} panels the plan-view F1, at 5~cm and 2.5~cm. $^{*}$The 360\textdegree{} side views use the uncorrected, weakly constrained vertical scale (Supplementary Methods S2).}
\label{fig:overlay_mung}
\end{figure}

\begin{figure}[t!]
\centering

\textbf{(A)} Mungbean, DC1\\
\includegraphics[width=0.98\textwidth,height=0.17\textheight,keepaspectratio]{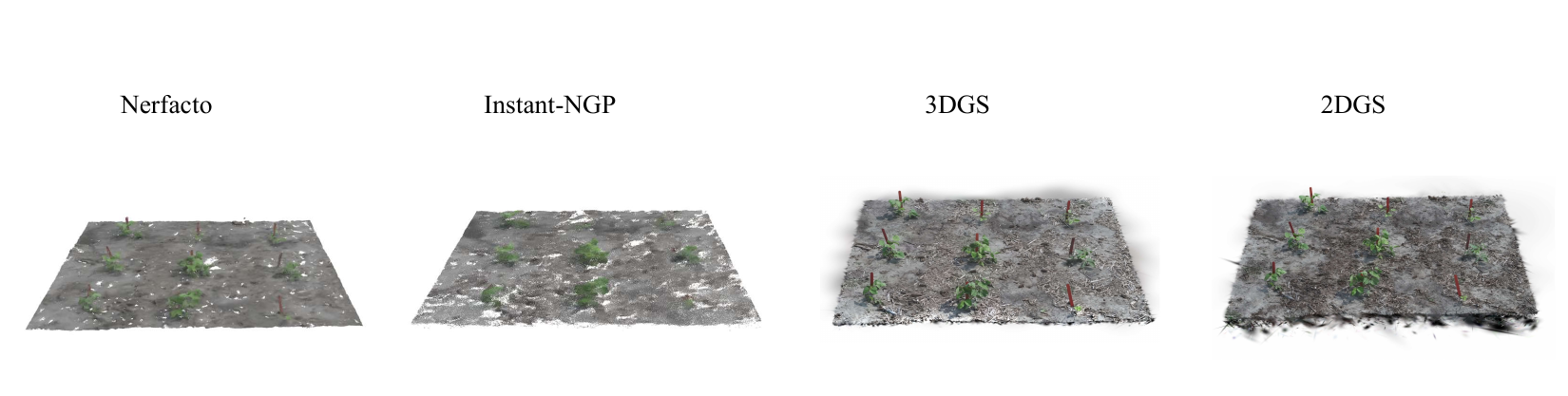}

\vspace{3mm}

\textbf{(B)} Soybean, DC1\\
\includegraphics[width=0.98\textwidth,height=0.17\textheight,keepaspectratio]{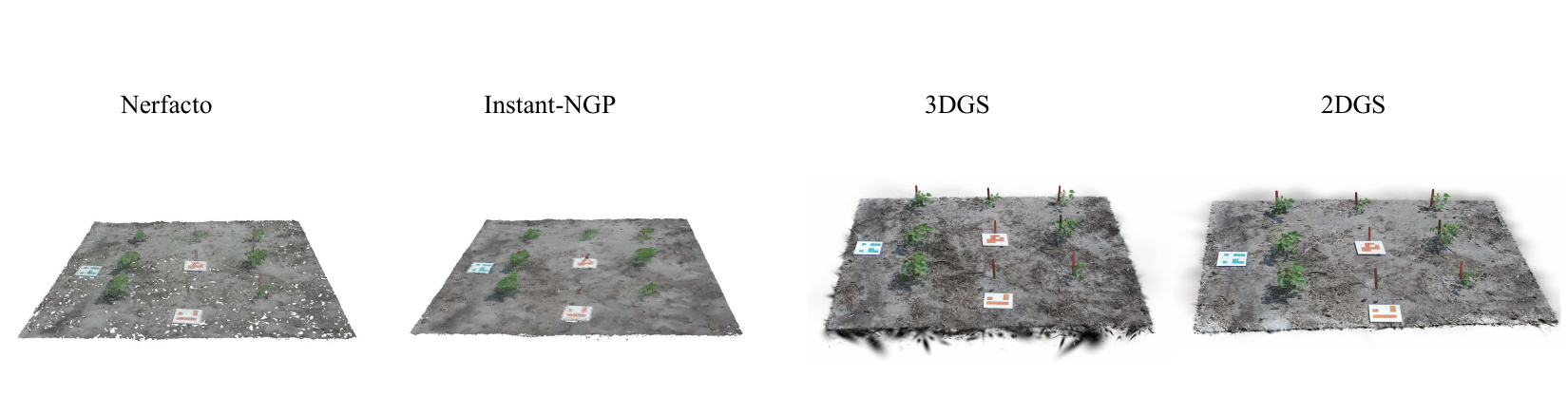}

\vspace{3mm}

\textbf{(C)} Mungbean, DC3\\
\includegraphics[width=0.98\textwidth,height=0.17\textheight,keepaspectratio]{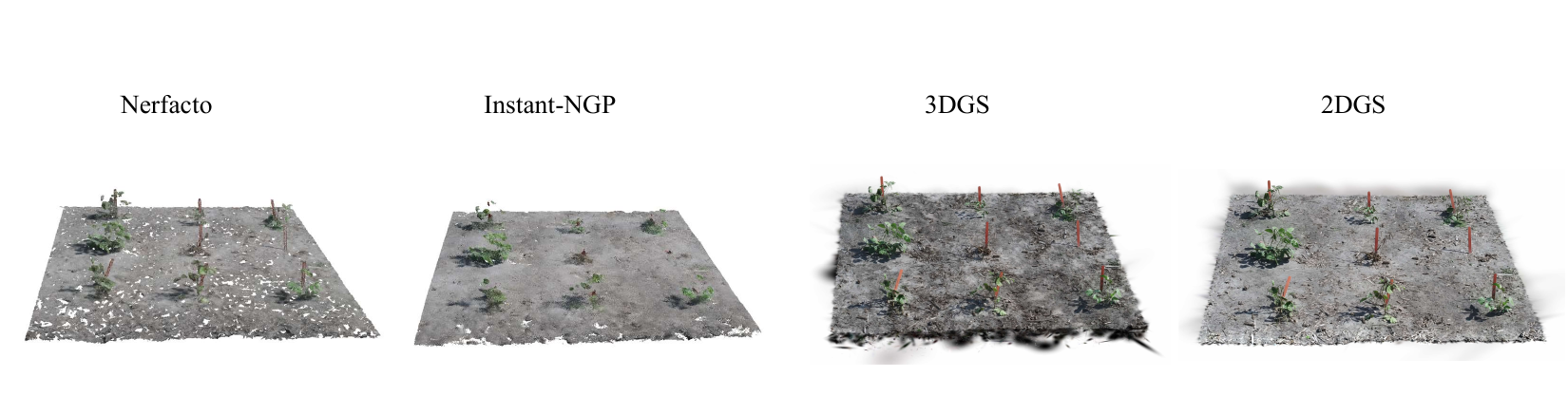}

\vspace{3mm}

\textbf{(D)} Soybean, DC3\\
\includegraphics[width=0.98\textwidth,height=0.17\textheight,keepaspectratio]{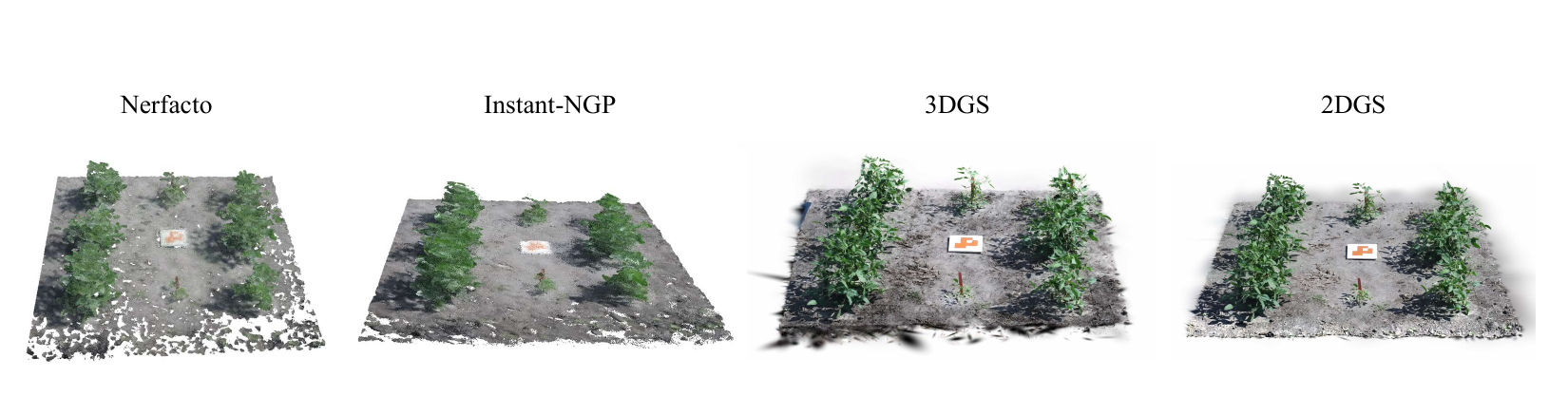}

\caption{Plot-level drone reconstructions for the dates not shown in Figure~6 of the main text. \textbf{(A)} Mungbean, DC1. \textbf{(B)} Soybean, DC1. \textbf{(C)} Mungbean, DC3. \textbf{(D)} Soybean, DC3. Each row compares Nerfacto, Instant-NGP, 3D Gaussian Splatting (3DGS), and 2D Gaussian Splatting (2DGS); DC2 is shown in Figures~6A and 6B of the main text.}
\label{fig:appendix_drone}
\end{figure}

\begin{figure}[t!]
\centering

\textbf{(A)} Mungbean, DC2\\
\includegraphics[width=0.98\textwidth,height=0.17\textheight,keepaspectratio]{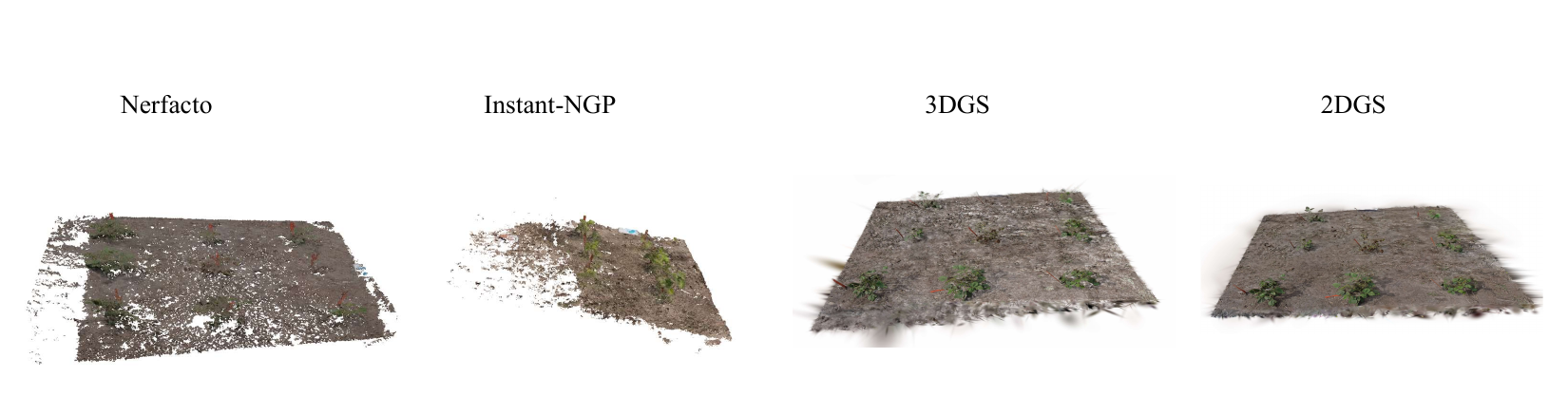}

\vspace{3mm}

\textbf{(B)} Soybean, DC2\\
\includegraphics[width=0.98\textwidth,height=0.17\textheight,keepaspectratio]{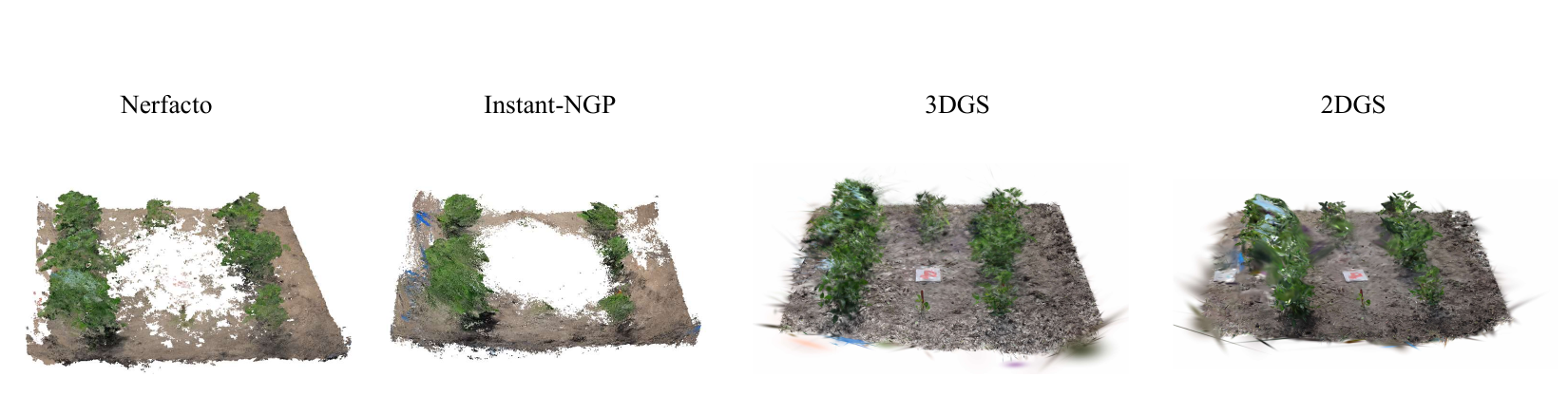}

\vspace{3mm}

\textbf{(C)} Mungbean, DC3\\
\includegraphics[width=0.98\textwidth,height=0.17\textheight,keepaspectratio]{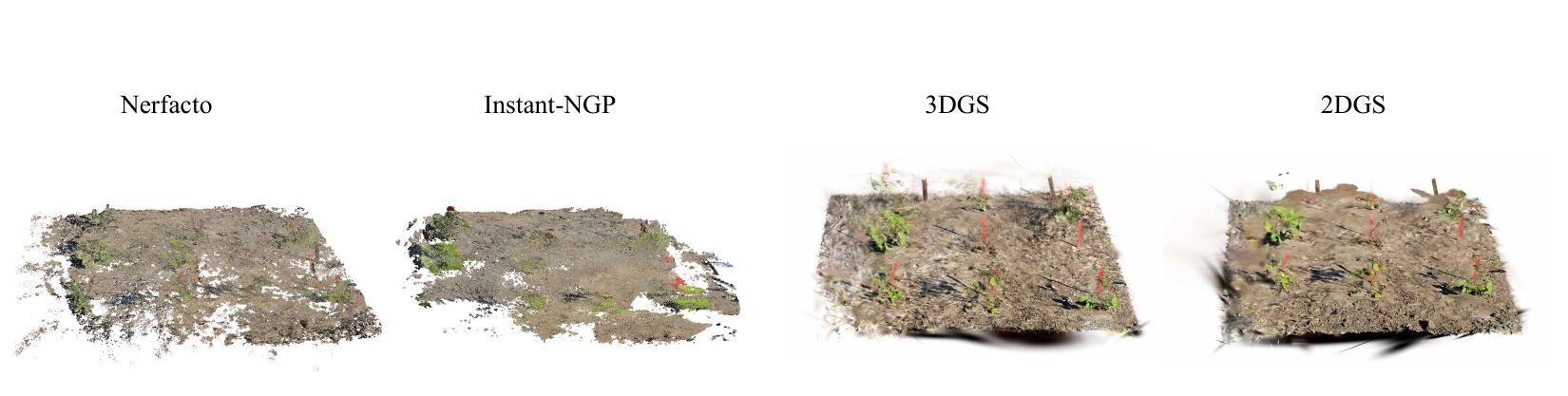}

\vspace{3mm}

\textbf{(D)} Soybean, DC3\\
\includegraphics[width=0.98\textwidth,height=0.17\textheight,keepaspectratio]{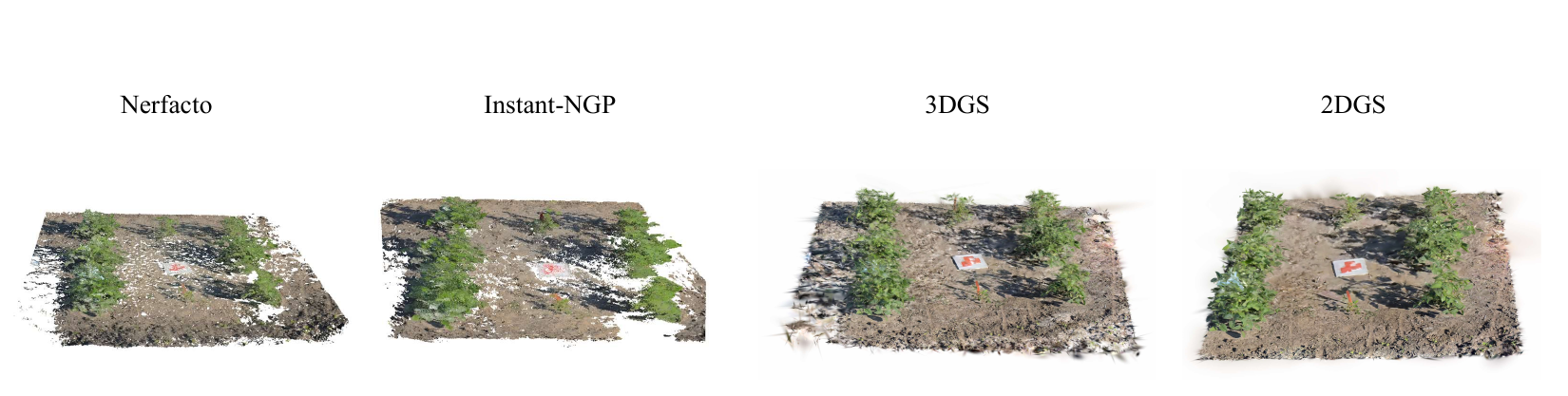}

\caption{Plot-level 360\textdegree{} robot reconstructions for the dates not shown in Figure~6 of the main text. \textbf{(A)} Mungbean, DC2. \textbf{(B)} Soybean, DC2. \textbf{(C)} Mungbean, DC3. \textbf{(D)} Soybean, DC3. Each row compares Nerfacto, Instant-NGP, 3D Gaussian Splatting (3DGS), and 2D Gaussian Splatting (2DGS); DC1 is shown in Figures~6C and 6D of the main text.}
\label{fig:appendix_360}
\end{figure}

\clearpage
\end{document}